\documentclass[letterpaper]{article} %
\usepackage[preprint]{aaai2027}  %
\usepackage[hyphens]{url}  %
\usepackage{graphicx} %
\usepackage{natbib}  %
\usepackage{caption} %
\usepackage{booktabs}
\usepackage{amsmath}
\usepackage{amssymb}
\usepackage{array}
\usepackage{multirow}
\usepackage{listings}
\usepackage{placeins}
\DeclareCaptionStyle{ruled}{labelfont=normalfont,labelsep=colon,strut=off} %
\pdftrailerid{}

\def\stkx#1 [#2]\relax{\begin{tabular}[t]{@{}r@{}}#1\\\relax[#2]\end{tabular}}
\newcommand{\stk}[1]{\expandafter\stkx#1\relax}

\newcommand{\plain}{\textsc{Plain}}
\newcommand{\chat}{\textsc{Chat}}
\newcommand{\roles}{\textsc{Roles}}

\newcommand{\MainProblems}{500}
\newcommand{\MainAnswers}{4}
\newcommand{\MainTemp}{0.6}
\newcommand{\MainTopP}{0.95}
\newcommand{\MainTokens}{2,048}
\newcommand{\EntropyAnswers}{2}
\newcommand{\EntropyTemp}{1}
\newcommand{\EntropyTokens}{1,536}
\newcommand{\TrainSteps}{70}
\newcommand{\LoRARank}{32}

\newcommand{\PassBudget}{64}
\newcommand{\OlympiadBudget}{32}
\newcommand{\OlympiadProblems}{578}
\newcommand{\DerailWindow}{30}
\newcommand{\DerailThreshold}{2}
\newcommand{\Confidence}{95\%}

\newcommand{\EntropyBonusSmall}{.003}
\newcommand{\EntropyBonusLarge}{.01}

\newcommand{\PromptArmCount}{five}
\newcommand{\RecipeTrainProblems}{5,528}
\newcommand{\RecipeMathLevels}{3--5}
\newcommand{\RecipePromptsPerStep}{16}
\newcommand{\RecipeRolloutsPerPrompt}{8}
\newcommand{\RecipeAnswersPerStep}{128}
\newcommand{\RecipeLearningRate}{$1\mathbin{\times}10^{-5}$}
\newcommand{\RecipeClip}{0.2}
\newcommand{\RecipeKL}{0}
\newcommand{\RecipePromptTokens}{512}
\newcommand{\RecipeResponseTokens}{1,536}
\newcommand{\RecipeRolloutTemp}{1.0}
\newcommand{\RecipeRolloutTopP}{1.0}
\newcommand{\RecipeLoRAAlpha}{64}
\newcommand{\RecipeMicroBatch}{1}
\newcommand{\RecipePPOEpochs}{1}
\newcommand{\RecipeWarmup}{5\%}
\newcommand{\RecipeGradientClip}{1.0}
\newcommand{\RecipeEvalMinModelLen}{4,096}
\newcommand{\RecipeBootstrapResamples}{2,000}
\newcommand{\RecipeBootstrapSeed}{0}
\newcommand{\RecipeMatchedSeeds}{0 and 1}
\newcommand{\RecipeMainAlgorithmSeed}{0}
\newcommand{\RecipeSamplingSeed}{0}
\newcommand{\RecipeSamplingSeedException}{1}
\newcommand{\RecipeCorrectReward}{1}
\newcommand{\RecipeWrongReward}{0}
\newcommand{\RecipeGpuCount}{two}
\newcommand{\VerlVersion}{0.7.1}
\newcommand{\VllmVersion}{0.11.2}
\newcommand{\TransformersVersion}{4.57.6}
\newcommand{\TorchVersion}{2.9.0}
\newcommand{\QualUid}{0}
\newcommand{\RolesStopStep}{69}

\newcommand{\RolesOwnXDrop}{$-$0.131 [arm-side CI $-$0.148,$-$0.116]}
\newcommand{\RolesLockedXDrop}{$-$0.113}
\newcommand{\RolesLockMiss}{$-$0.018}
\newcommand{\RolesFiveArmRho}{+1.00}
\newcommand{\StopQTwoChatTrunc}{35.5\%}
\newcommand{\StopQTwoPenaltyStandard}{+26.75 [+23.40,+30.00]}
\newcommand{\StopQTwoPenaltyLenient}{+24.55 [+21.20,+27.80]}
\newcommand{\StopQTwoPenaltyCompleted}{+7.55 [+4.34,+10.76]}
\newcommand{\StopOatRepairStandard}{+26.80 [+23.10,+30.35]}
\newcommand{\StopOatRepairLenient}{+24.60 [+20.85,+28.15]}
\newcommand{\StopOatRepairCompleted}{+7.62 [+3.96,+11.43]}
\newcommand{\StopQThreePenaltyStandard}{+4.00 [+1.85,+6.20]}
\newcommand{\StopQThreePenaltyLenient}{+3.95 [+1.80,+6.15]}
\newcommand{\StopQThreePenaltyCompleted}{+3.04 [+0.73,+5.51]}
\newcommand{\StopQThreeGrpoStandard}{+3.85 [+1.25,+6.40]}
\newcommand{\StopQThreeGrpoLenient}{+3.80 [+1.20,+6.35]}
\newcommand{\StopQThreeGrpoCompleted}{+2.34 [$-$0.50,+5.10]}
\newcommand{\StopQThreeDrStandard}{+3.25 [+0.45,+6.05]}
\newcommand{\StopQThreeDrLenient}{+3.20 [+0.40,+6.00]}
\newcommand{\StopQThreeDrCompleted}{+2.31 [$-$0.79,+5.44]}
\newcommand{\StopQThreeRlooStandard}{+2.80 [+0.15,+5.35]}
\newcommand{\StopQThreeRlooLenient}{+2.75 [+0.10,+5.35]}
\newcommand{\StopQThreeRlooCompleted}{+1.71 [$-$1.21,+4.41]}
\newcommand{\LongCapTokens}{3,072}
\newcommand{\QTwoContextTokens}{4,096}
\newcommand{\LongCapExtraRoom}{50\%}

\newcommand{\LongQTwoPenaltyStandard}{+27.00 [+23.55,+30.40]}
\newcommand{\LongQTwoPenaltyChange}{+0.25 [$-$0.50,+1.00]}
\newcommand{\LongQTwoChatStillTruncated}{645/711}
\newcommand{\LongQThreePenaltyStandard}{+4.00 [+1.85,+6.20]}
\newcommand{\LongQThreePenaltyChange}{+0.00 [$-$1.10,+1.05]}
\newcommand{\LongQThreeGrpoStandard}{+4.35 [+1.75,+6.95]}
\newcommand{\LongQThreeGrpoChange}{+0.50 [$-$0.90,+1.95]}

\newcommand{\QThreeBaseMathCell}{60.0 [56.6, 63.1]}
\newcommand{\QThreeBaseMathPassCell}{92.2 [89.8, 94.4]}
\newcommand{\QThreeBaseOlyCell}{25.3 [22.7, 27.9]}
\newcommand{\QThreeBaseOlyPassCell}{60.4 [56.4, 64.4]}
\newcommand{\QThreeGrpoMathCell}{64.2 [61.0, 67.4]}
\newcommand{\QThreeGrpoMathPassCell}{94.4 [92.4, 96.4]}
\newcommand{\QThreeGrpoOlyCell}{28.3 [25.4, 31.2]}
\newcommand{\QThreeGrpoOlyPassCell}{63.1 [59.0, 67.1]}
\newcommand{\QThreePlainMathCell}{65.0 [61.3, 68.4]}
\newcommand{\QThreePlainMathPassCell}{94.4 [92.2, 96.2]}
\newcommand{\QTwoGrpoMathCell}{61.6 [58.6, 64.7]}
\newcommand{\QTwoGrpoMathPassCell}{93.2 [90.8, 95.4]}
\newcommand{\QTwoGrpoOlyCell}{31.0 [28.0, 34.0]}
\newcommand{\QTwoGrpoOlyPassCell}{64.2 [60.4, 67.8]}
\newcommand{\QTwoDrMathCell}{62.2 [59.0, 65.4]}
\newcommand{\QTwoDrMathPassCell}{93.8 [91.4, 95.8]}
\newcommand{\QTwoDrOlyCell}{31.2 [28.4, 34.3]}
\newcommand{\QTwoDrOlyPassCell}{63.8 [59.9, 67.6]}
\newcommand{\QTwoRlooMathCell}{61.0 [57.9, 64.2]}
\newcommand{\QTwoRlooMathPassCell}{93.2 [91.0, 95.2]}
\newcommand{\CrossMathPassOneDiff}{+2.50 [+1.80,+3.30]}
\newcommand{\CrossMathPassHighDiff}{+1.10 [$-$0.30,+2.60]}
\newcommand{\CrossOlyPassOneDiff}{+2.30 [+1.50,+3.00]}
\newcommand{\CrossOlyPassHighDiff}{+1.60 [$-$1.30,+4.60]}

\newcommand{\ScaleModels}{six}

\newcommand{\ScaleEntropyRange}{0.20--0.77}
\newcommand{\ScaleAccuracyRange}{11--26}
\newcommand{\QTwoFiveMathPlainEnt}{0.358}
\newcommand{\QTwoFiveMathChatEnt}{0.889}
\newcommand{\QTwoFiveMathPlainAcc}{48.7}
\newcommand{\QTwoFiveMathChatAcc}{22.9}
\newcommand{\QThreeSmallPlainEnt}{0.428}
\newcommand{\QThreeSmallChatEnt}{1.180}
\newcommand{\QThreeSmallPlainAcc}{39.7}
\newcommand{\QThreeSmallChatAcc}{28.7}
\newcommand{\QThreeFourPlainEnt}{0.305}
\newcommand{\QThreeFourChatEnt}{1.077}
\newcommand{\QThreeFourPlainAcc}{58.0}
\newcommand{\QThreeFourChatAcc}{39.9}
\newcommand{\QTwoFiveSevenPlainEnt}{0.412}
\newcommand{\QTwoFiveSevenChatEnt}{0.707}
\newcommand{\QTwoFiveSevenPlainAcc}{47.3}
\newcommand{\QTwoFiveSevenChatAcc}{25.7}
\newcommand{\QTwoFiveMathSevenPlainEnt}{0.320}
\newcommand{\QTwoFiveMathSevenChatEnt}{0.519}
\newcommand{\QTwoFiveMathSevenPlainAcc}{51.5}
\newcommand{\QTwoFiveMathSevenChatAcc}{29.7}
\newcommand{\QThreeEightPlainEnt}{0.214}
\newcommand{\QThreeEightChatEnt}{0.738}
\newcommand{\QThreeEightPlainAcc}{63.8}
\newcommand{\QThreeEightChatAcc}{42.7}
\newcommand{\QTwoFiveMathEnt}{+0.531 [+0.420,+0.644]}
\newcommand{\QTwoFiveMathAcc}{$-$25.80 [$-$30.00,$-$21.30]}
\newcommand{\QThreeSmallEnt}{+0.752 [+0.632,+0.878]}
\newcommand{\QThreeSmallAcc}{$-$11.00 [$-$14.50,$-$7.50]}
\newcommand{\QThreeFourEnt}{+0.772 [+0.664,+0.888]}
\newcommand{\QThreeFourAcc}{$-$18.10 [$-$21.50,$-$14.50]}
\newcommand{\QTwoFiveSevenEnt}{+0.295 [+0.222,+0.368]}
\newcommand{\QTwoFiveSevenAcc}{$-$21.60 [$-$25.70,$-$17.60]}
\newcommand{\QTwoFiveMathSevenEnt}{+0.198 [+0.144,+0.253]}
\newcommand{\QTwoFiveMathSevenAcc}{$-$21.80 [$-$25.50,$-$17.70]}
\newcommand{\QThreeEightEnt}{+0.524 [+0.460,+0.595]}
\newcommand{\QThreeEightAcc}{$-$21.10 [$-$24.90,$-$17.30]}
\newcommand{\ChatDerailRange}{34--49\%}
\newcommand{\ChatEntropyAfterRange}{64--85\%}
\newcommand{\HumanWindowCount}{120}
\newcommand{\HumanWindowTokens}{60}
\newcommand{\HumanWindowsPerKind}{20}
\newcommand{\HumanBaseCount}{three}

\newcommand{\HumanRaterCountCap}{Two}
\newcommand{\HumanFirstAgree}{74.2\%}
\newcommand{\HumanFirstKappa}{0.53}
\newcommand{\HumanFirstRaterOneMainFlagged}{34/40}
\newcommand{\HumanFirstRaterOneMainClean}{5/40}
\newcommand{\HumanFirstRaterTwoMainFlagged}{19/40}
\newcommand{\HumanFirstRaterTwoMainClean}{1/40}
\newcommand{\HumanFirstRaterTwoMainUnclear}{5/40}
\newcommand{\HumanDisagreementCount}{31}
\newcommand{\HumanAdjudAgreeCount}{28/31}
\newcommand{\HumanAdjudKappa}{0.76}
\newcommand{\HumanUnresolvedCount}{three}
\newcommand{\HumanMainFlaggedD}{29/38}
\newcommand{\HumanMainFlaggedPct}{76\%}
\newcommand{\HumanMainCleanD}{3/40}
\newcommand{\HumanMainCleanPct}{8\%}
\newcommand{\HumanQTwoFlaggedD}{14/19}
\newcommand{\HumanQTwoCleanD}{0/20}
\newcommand{\HumanQThreeFlaggedD}{15/19}
\newcommand{\HumanQThreeCleanD}{3/20}
\newcommand{\HumanGeneralFlaggedD}{19/20}
\newcommand{\HumanGeneralCleanD}{13/19}

\newcommand{\HumanAllFlaggedD}{48/58}
\newcommand{\HumanAllCleanD}{16/59}
\newcommand{\BlindDerailedCount}{29/40}

\newcommand{\RaterAgreeCount}{102/119}

\newcommand{\NonQwenControlsLower}{four}
\newcommand{\QTwoRolesEnt}{$-$0.014 [$-$0.064,+0.036]}
\newcommand{\QTwoRolesAcc}{$-$3.80 [$-$7.30,$-$0.20]}
\newcommand{\QThreeRolesEnt}{$-$0.112 [$-$0.149,$-$0.073]}
\newcommand{\QThreeRolesAcc}{+4.80 [+1.60,+7.90]}
\newcommand{\QTwoTextEnt}{+0.200 [+0.133,+0.270]}
\newcommand{\QTwoTextAcc}{$-$15.20 [$-$18.90,$-$11.30]}
\newcommand{\QThreeTextEnt}{+0.093 [+0.048,+0.136]}
\newcommand{\QThreeTextAcc}{$-$6.60 [$-$10.50,$-$2.90]}
\newcommand{\QTwoSysEnt}{+0.313 [+0.228,+0.403]}
\newcommand{\QTwoSysAcc}{$-$16.50 [$-$20.20,$-$12.90]}
\newcommand{\QThreeSysEnt}{+0.403 [+0.315,+0.500]}
\newcommand{\QThreeSysAcc}{$-$5.30 [$-$8.70,$-$2.00]}
\newcommand{\QTwoUserEnt}{+0.137 [+0.068,+0.208]}
\newcommand{\QTwoUserAcc}{$-$16.60 [$-$20.40,$-$12.70]}
\newcommand{\QThreeUserEnt}{+0.413 [+0.335,+0.503]}
\newcommand{\QThreeUserAcc}{$-$9.50 [$-$12.70,$-$6.10]}
\newcommand{\QTwoBothEnt}{+0.323 [+0.236,+0.420]}
\newcommand{\QTwoBothAcc}{$-$26.40 [$-$30.60,$-$22.30]}
\newcommand{\QThreeBothEnt}{+0.352 [+0.255,+0.449]}
\newcommand{\QThreeBothAcc}{$-$6.70 [$-$10.30,$-$3.10]}
\newcommand{\QTwoMissingUserEntropy}{+0.237 [+0.097,+0.371]}
\newcommand{\QThreeMissingUserEntropy}{+0.357 [+0.225,+0.495]}
\newcommand{\QTwoMissingUserAccuracy}{+1.8 [$-$1.3,+4.9]}

\newcommand{\QTwoSystemInstructionEntropy}{+0.016 [$-$0.096,+0.135]}
\newcommand{\QThreeSystemInstructionEntropy}{$-$0.067 [$-$0.186,+0.049]}
\newcommand{\QTwoSystemInstructionAccuracy}{$-$11.2 [$-$14.6,$-$7.9]}

\newcommand{\ChatCutPercentRange}{22--23\%}
\newcommand{\ChatEntropySuffixShareRange}{77--78\%}

\newcommand{\PlainCutPercentRange}{54--59\%}

\newcommand{\DetectorChatPercentRange}{18--27\%}
\newcommand{\DetectorPlainPercentRange}{50--70\%}
\newcommand{\FourBCommonSteps}{37--38}

\newcommand{\QThreePassOneDiff}{$-$0.80 [$-$1.20,$-$0.40]}
\newcommand{\QThreePassSixtyFourDiff}{+0.00 [$-$1.80,+1.80]}

\newcommand{\QTwoBaseLoss}{26.75}

\newcommand{\QTwoAccountingRows}{eight}

\newcommand{\QFourStep}{35}
\newcommand{\QFourAccountingRows}{two}
\newcommand{\QFourBasePenCI}{+5.05 [+2.95,+7.20]}
\newcommand{\QFourSZeroReported}{+8.35 [+6.45,+10.40]}
\newcommand{\QFourSZeroFair}{+2.35 [+0.65,+4.15]}
\newcommand{\QFourSZeroRepair}{+6.00 [+3.60,+8.25]}
\newcommand{\QFourSZeroResidual}{+0.95 [$-$0.50,+2.35]}
\newcommand{\QFourSOneReported}{+8.30 [+6.40,+10.20]}
\newcommand{\QFourSOneFair}{+2.10 [+0.65,+3.65]}
\newcommand{\QFourSOneRepair}{+6.20 [+4.00,+8.45]}
\newcommand{\QFourSOneResidual}{+1.15 [$-$0.50,+2.70]}
\newcommand{\QTwoBasePenCI}{+26.75 [+23.40,+30.00]}
\newcommand{\AOneReported}{+27.15 [+23.90,+30.40]}
\newcommand{\AOneFair}{+0.15 [$-$1.35,+1.75]}
\newcommand{\AOneRepair}{+27.00 [+23.55,+30.30]}
\newcommand{\AOneResidual}{+0.25 [$-$1.80,+2.40]}
\newcommand{\ATwoReported}{+25.30 [+22.00,+28.55]}
\newcommand{\ATwoFair}{$-$0.15 [$-$1.70,+1.40]}
\newcommand{\ATwoRepair}{+25.45 [+21.75,+29.05]}
\newcommand{\ATwoResidual}{$-$1.30 [$-$3.70,+1.05]}
\newcommand{\AThreeReported}{+28.45 [+25.10,+31.75]}
\newcommand{\AThreeFair}{+1.55 [$-$0.05,+3.20]}
\newcommand{\AThreeRepair}{+26.90 [+23.20,+30.35]}
\newcommand{\AThreeResidual}{+0.15 [$-$2.00,+2.20]}
\newcommand{\AFourReported}{+26.85 [+23.65,+30.15]}
\newcommand{\AFourFair}{+1.10 [$-$0.35,+2.45]}
\newcommand{\AFourRepair}{+25.75 [+22.25,+29.20]}
\newcommand{\AFourResidual}{$-$1.00 [$-$3.20,+1.20]}
\newcommand{\AFiveReported}{+26.45 [+23.25,+29.70]}
\newcommand{\AFiveFair}{+0.55 [$-$0.75,+1.80]}
\newcommand{\AFiveRepair}{+25.90 [+22.45,+29.40]}
\newcommand{\AFiveResidual}{$-$0.85 [$-$3.00,+1.40]}
\newcommand{\ASixReported}{+27.15 [+23.90,+30.40]}
\newcommand{\ASixFair}{+1.80 [+0.35,+3.15]}
\newcommand{\ASixRepair}{+25.35 [+21.85,+28.75]}
\newcommand{\ASixResidual}{$-$1.40 [$-$3.45,+0.90]}
\newcommand{\ASevenReported}{+26.80 [+23.55,+30.00]}
\newcommand{\ASevenFair}{+1.05 [$-$0.55,+2.55]}
\newcommand{\ASevenRepair}{+25.75 [+22.25,+29.20]}
\newcommand{\ASevenResidual}{$-$1.00 [$-$3.20,+1.25]}
\newcommand{\AEightReported}{+24.40 [+21.35,+27.40]}
\newcommand{\AEightFair}{$-$0.05 [$-$1.10,+1.00]}
\newcommand{\AEightRepair}{+24.45 [+21.15,+27.65]}
\newcommand{\AEightResidual}{$-$2.30 [$-$4.70,+0.05]}
\newcommand{\QThreeBasePenCI}{+4.00 [+1.85,+6.20]}
\newcommand{\QNineGReported}{+9.05 [+7.00,+11.10]}
\newcommand{\QNineGFair}{+5.20 [+3.40,+7.10]}
\newcommand{\QNineGRepair}{+3.85 [+1.25,+6.40]}
\newcommand{\QNineGResidual}{$-$0.15 [$-$2.10,+1.55]}
\newcommand{\QNineDReported}{+9.60 [+7.50,+11.75]}
\newcommand{\QNineDFair}{+6.35 [+4.35,+8.35]}
\newcommand{\QNineDRepair}{+3.25 [+0.45,+6.05]}
\newcommand{\QNineDResidual}{$-$0.75 [$-$2.75,+1.30]}
\newcommand{\QNineRReported}{+8.20 [+6.15,+10.30]}
\newcommand{\QNineRFair}{+5.40 [+3.55,+7.10]}
\newcommand{\QNineRRepair}{+2.80 [+0.15,+5.35]}
\newcommand{\QNineRResidual}{$-$1.20 [$-$3.05,+0.70]}

\newcommand{\OatReported}{+38.75 [+35.35,+42.25]}
\newcommand{\OatFair}{+11.95 [+9.50,+14.40]}
\newcommand{\OatRepair}{+26.80 [+23.10,+30.35]}
\newcommand{\OatResidual}{+0.05 [$-$1.70,+1.75]}

\newcommand{\OatSevenBaseChat}{47.00\%}
\newcommand{\OatSevenBasePlain}{68.90\%}
\newcommand{\OatSevenBaseRoles}{69.05\%}
\newcommand{\OatSevenChat}{79.15\%}
\newcommand{\OatSevenPlain}{79.50\%}
\newcommand{\OatSevenRoles}{79.90\%}
\newcommand{\OatSevenPenalty}{+21.90 [+18.40,+25.15]}
\newcommand{\OatSevenReported}{+32.15 [+28.75,+35.60]}
\newcommand{\OatSevenFair}{+10.60 [+8.35,+12.95]}
\newcommand{\OatSevenRepair}{+21.55 [+17.50,+25.35]}
\newcommand{\OatSevenResidual}{$-$0.35 [$-$2.15,+1.45]}

\newcommand{\OatSevenRolesGain}{+10.85 [+8.55,+13.10]}
\newcommand{\OatSevenBaseChatTrunc}{20.85\%}
\newcommand{\OatSevenTensorParallel}{2}
\newcommand{\SimpleRlPenalty}{+15.15 [+12.40,+17.75]}
\newcommand{\SimpleRlReported}{+26.30 [+23.55,+28.95]}
\newcommand{\SimpleRlFair}{+11.60 [+9.40,+13.70]}
\newcommand{\SimpleRlRepair}{+14.70 [+11.70,+17.80]}
\newcommand{\SimpleRlResidual}{$-$0.45 [$-$1.90,+1.05]}

\newcommand{\PiRegistered}{$-$28.00 [$-$31.45,$-$24.55]}
\newcommand{\PiOsrScore}{31.75\%}
\newcommand{\PiOsrBaseScore}{59.75\%}
\newcommand{\PiOsrStopScore}{32.40\%}
\newcommand{\PiOsrStopBaseScore}{59.30\%}
\newcommand{\PiOsrStopGain}{$-$26.90}
\newcommand{\PiPenalty}{+1.75 [$-$0.55,+4.25]}
\newcommand{\PiFair}{+9.20 [+6.85,+11.40]}
\newcommand{\PiRepair}{$-$37.20 [$-$41.50,$-$32.95]}
\newcommand{\PiResidual}{$-$38.95 [$-$42.45,$-$35.45]}

\newcommand{\PiChatScore}{69.75\%}
\newcommand{\PiChatBaseScore}{34.75\%}
\newcommand{\PiChatGain}{+35.00 [+31.75,+38.20]}

\newcommand{\PiAuthorsGain}{+37.60 [+32.60,+42.40]}
\newcommand{\PiAuthorsScore}{74.00\%}
\newcommand{\PiAuthorsBaseScore}{36.40\%}
\newcommand{\PiPlainScore}{70.70\%}
\newcommand{\PiPlainBaseScore}{61.50\%}

\newcommand{\HeldPrediction}{+1.71}
\newcommand{\HeldPredictionPI}{[$-$3.24,+6.66]}
\newcommand{\HeldObserved}{+0.55 [$-$2.10,+3.15]}
\newcommand{\HeldMiss}{$-$1.16}

\newcommand{\HeldEntropyPred}{+0.401 [+0.344,+0.459]}
\newcommand{\HeldEntropyObs}{+0.327 [arm-side sensitivity +0.286,+0.359]}

\newcommand{\HeldPenalty}{+2.35 [+0.15,+4.50]}
\newcommand{\ChatmlUserPenalty}{+4.65 [+2.40,+6.85]}
\newcommand{\ChatmlUserRepair}{+2.25 [$-$0.50,+4.85]}

\newcommand{\HeldOriginSlope}{0.669 [0.327,0.982]}
\newcommand{\HeldOriginArms}{three}

\newcommand{\HeldOriginPrediction}{+1.57 [+0.09,+3.30]}
\newcommand{\HeldOriginMiss}{$-$1.02 [$-$3.08,+0.91]}

\newcommand{\HeldLockedEntropyDf}{one}
\newcommand{\HeldBootstrapCells}{13}
\newcommand{\StopMaxMathChange}{0.45}
\newcommand{\HeldStopRepair}{+0.45 [$-$2.15,+3.10]}
\newcommand{\HeldStopMiss}{$-$1.26}

\newcommand{\AdaPenalty}{+1.75 [$-$0.55,+4.25]}
\newcommand{\AdaReported}{+16.05 [+13.45,+18.85]}
\newcommand{\AdaFair}{+13.10 [+10.65,+15.60]}
\newcommand{\AdaRepair}{+2.95 [+0.05,+6.00]}
\newcommand{\AdaResidual}{+1.20 [$-$0.65,+3.00]}

\newcommand{\RuleOneMissThreshold}{3.0}

\newcommand{\GsmQTwoPenalty}{+31.25 [+29.26,+33.21]}
\newcommand{\GsmQTwoFairRange}{+0.63 to +2.60}
\newcommand{\GsmQTwoRepairRange}{+26.31 to +31.94}
\newcommand{\GsmQTwoNuminaResidual}{$-$4.95 [$-$6.35,$-$3.45]}
\newcommand{\GsmQThreePenalty}{+9.65 [+7.81,+11.47]}
\newcommand{\GsmQThreeGrpoFair}{+9.31 [+8.11,+10.52]}
\newcommand{\GsmQThreeGrpoRepair}{+11.20 [+9.21,+13.13]}
\newcommand{\GsmQThreeDrFair}{+9.10 [+7.90,+10.33]}
\newcommand{\GsmQThreeDrRepair}{+12.11 [+10.06,+14.04]}
\newcommand{\GsmQThreeRlooFair}{+7.16 [+5.99,+8.38]}
\newcommand{\GsmQThreeRlooRepair}{+13.48 [+11.49,+15.35]}
\newcommand{\SftMathReported}{+12.45 [+8.50,+16.40]}
\newcommand{\SftMathFair}{$-$13.50 [$-$16.15,$-$10.65]}
\newcommand{\SftMathRepair}{+25.95 [+21.95,+29.85]}
\newcommand{\SftNuminaZeroRepair}{+29.95 [+26.00,+33.70]}
\newcommand{\SftNuminaOneRepair}{+30.10 [+26.50,+33.65]}
\newcommand{\SftNuminaZeroFair}{+4.55 [+2.00,+7.15]}
\newcommand{\SftNuminaOneFair}{+5.60 [+3.00,+8.10]}
\newcommand{\SftGsmMathFair}{+1.63 [$-$0.13,+3.28]}
\newcommand{\SftGsmMathRepair}{+30.33 [+28.09,+32.62]}
\newcommand{\SftGsmNuminaZeroFair}{+11.71 [+10.18,+13.31]}
\newcommand{\SftGsmNuminaZeroRepair}{+31.18 [+28.94,+33.43]}
\newcommand{\SftGsmNuminaOneFair}{+12.23 [+10.65,+13.80]}
\newcommand{\SftGsmNuminaOneRepair}{+30.65 [+28.45,+32.77]}
\newcommand{\CrossEligibility}{10}

\newcommand{\CrossSessionHours}{12}
\newcommand{\CrossQTwoPlain}{61.50}
\newcommand{\CrossQTwoChat}{34.75}
\newcommand{\CrossQTwoUser}{27.15}
\newcommand{\CrossQTwoPenaltyCI}{+26.75 [+23.35,+30.00]}
\newcommand{\CrossQTwoGateDiffCI}{0.00 [$-$0.35,+0.35]}
\newcommand{\CrossQThreePlain}{58.90}
\newcommand{\CrossQThreeChat}{55.05}
\newcommand{\CrossQThreeUser}{54.30}
\newcommand{\CrossQThreePenaltyCI}{+3.85 [+1.70,+6.15]}
\newcommand{\CrossQThreeGateDiffCI}{+0.15 [$-$0.60,+0.85]}
\newcommand{\CrossDeepSeekPlain}{4.40}
\newcommand{\CrossLlamaPlain}{2.25}
\newcommand{\CrossLlamaChat}{0.55}
\newcommand{\CrossLlamaUser}{1.85}
\newcommand{\CrossLlamaPenaltyCI}{+1.70 [+1.00,+2.45]}
\newcommand{\CrossOlmoSevenPlain}{8.95}
\newcommand{\CrossOlmoSevenChat}{5.90}
\newcommand{\CrossOlmoSevenUser}{12.00}
\newcommand{\CrossOlmoSevenPenaltyCI}{+3.05 [+1.40,+4.60]}
\newcommand{\CrossMistralPlain}{1.15}
\newcommand{\CrossMistralChat}{1.15}
\newcommand{\CrossMistralUser}{0.75}
\newcommand{\CrossMistralPenaltyCI}{0.00 [$-$0.70,+0.65]}
\newcommand{\CrossOlmoOnePlain}{1.45}
\newcommand{\CrossOlmoOneChat}{1.15}
\newcommand{\CrossOlmoOneUser}{4.10}
\newcommand{\CrossOlmoOnePenaltyCI}{+0.30 [$-$0.40,+1.00]}
\newcommand{\CrossSmolPlain}{2.05}
\newcommand{\CrossSmolChat}{31.35}
\newcommand{\CrossSmolUser}{31.15}
\newcommand{\CrossSmolPenaltyCI}{$-$29.30 [$-$32.50,$-$26.40]}
\newcommand{\AimeTwentyFourProblems}{30}
\newcommand{\AimeTwentyFiveProblems}{30}
\newcommand{\AmcTwentyThreeProblems}{40}
\newcommand{\CompetitionProblems}{100}
\newcommand{\AimeTwentyFourPenalty}{+1.04 [$-$2.40,+4.69]}
\newcommand{\AimeTwentyFourFair}{+6.67 [$-$0.83,+14.79]}
\newcommand{\AimeTwentyFourShare}{0.13}
\newcommand{\AimeTwentyFivePenalty}{+0.00 [$-$0.83,+1.04]}
\newcommand{\AimeTwentyFiveFair}{+3.54 [+0.94,+6.77]}
\newcommand{\AimeTwentyFiveShare}{0.00}
\newcommand{\AmcTwentyThreePenalty}{+9.45 [+5.08,+14.14]}
\newcommand{\AmcTwentyThreeFair}{+12.66 [+6.80,+19.22]}
\newcommand{\AmcTwentyThreeShare}{0.45}
\newcommand{\CompetitionPooledPenalty}{+4.09 [+1.84,+6.31]}
\newcommand{\CompetitionPooledReported}{+12.59 [+8.38,+17.06]}
\newcommand{\CompetitionPooledFair}{+8.12 [+4.75,+11.78]}
\newcommand{\CompetitionPooledRepair}{+4.47 [+1.78,+7.16]}
\newcommand{\CompetitionPooledResidual}{+0.38 [$-$1.47,+2.25]}
\newcommand{\CompetitionPooledShare}{0.33}
\newcommand{\ImEndPenaltyChange}{+0.00 [$-$0.35,+0.35]}
\newcommand{\ImEndRepairChange}{$-$0.25 [$-$0.75,+0.20]}

\newcommand{\ImEndBaseContinued}{1/2,000}
\newcommand{\ImEndOatContinued}{0/2,000}
\newcommand{\ImStartTokenId}{151644}
\newcommand{\ImEndTokenId}{151645}
\newcommand{\EosTokenId}{151643}

\newcommand{\FourShotExampleCount}{four}
\newcommand{\FourShotNonQwenCount}{six}
\newcommand{\FourShotQwenReferenceCount}{two}

\newcommand{\FourShotDeepSeekPenalty}{+0.80 [$-$1.05,+2.55]}
\newcommand{\FourShotOlmoPenalty}{+3.25 [+1.50,+5.15]}
\newcommand{\FourShotLlamaPenalty}{$-$0.05 [$-$1.85,+1.70]}
\newcommand{\FourShotSmolPenalty}{$-$0.15 [$-$2.35,+2.00]}
\newcommand{\FourShotOlmoFreePenalty}{$-$1.70 [$-$3.35,+0.05]}
\newcommand{\FourShotOlmoStrictPlain}{16.05}
\newcommand{\FourShotOlmoStrictChat}{12.80}
\newcommand{\FourShotOlmoFreePlain}{17.65}
\newcommand{\FourShotOlmoFreeChat}{19.35}
\newcommand{\FourShotOlmoPlainBoxRate}{83.8\%}
\newcommand{\FourShotOlmoChatBoxRate}{62.1\%}

\newcommand{\FourShotQTwoPenalty}{+2.55 [+0.50,+4.70]}
\newcommand{\FourShotQThreePenalty}{$-$0.15 [$-$2.35,+1.90]}

\newcommand{\StopQTwoBasePlainTrunc}{3.0\%}

\newcommand{\StopOatChatTrunc}{2.1\%}
\newcommand{\StopOatPlainTrunc}{1.8\%}
\newcommand{\StopQThreeBasePlainTrunc}{4.6\%}
\newcommand{\StopQThreeBaseChatTrunc}{6.5\%}
\newcommand{\StopQThreeGrpoPlainTrunc}{3.8\%}
\newcommand{\StopQThreeGrpoChatTrunc}{3.1\%}
\newcommand{\StopQTwoBasePlainRetained}{500/500}
\newcommand{\StopQTwoBaseChatCompletedProblems}{447/500}
\newcommand{\StopOatPlainRetained}{499/500}
\newcommand{\StopOatChatRetained}{500/500}
\newcommand{\StopQThreeBasePlainRetained}{499/500}
\newcommand{\StopQThreeBaseChatRetained}{499/500}
\newcommand{\StopQThreeGrpoPlainRetained}{500/500}
\newcommand{\StopQThreeGrpoChatRetained}{499/500}
\newcommand{\StopOatRepairCompletedN}{446}
\newcommand{\StopQThreeRepairCompletedN}{498}

\title{Derail, Then Repair: How a Chat Template Inflates Reported RL Gains in Math Language Models}
\author{
    Tusher Bhomik,
    Soumik Bhattacharjee
}
\affiliations{
    Department of Computer Science and Engineering,\\
    Bangladesh University of Engineering and Technology (BUET), Dhaka, Bangladesh
}

\begin{document}
\raggedbottom

\maketitle

\begin{abstract}
Reinforcement learning with verifiable rewards (RLVR) is now a standard way to improve language models at math. A common setup trains a \emph{base model} (a pretrained model that was never taught to chat) while showing it every problem inside a \emph{chat template} (special markers that wrap the problem as a user message to a chatbot and ask for an assistant reply), and then reports the gain under that same template. We show that this setup can make RL look far more effective than it is. The chat template by itself breaks Qwen base models: on the MATH-500 benchmark, Qwen2.5-Math-1.5B drops from 61.5\% to 34.8\% accuracy, as many answers drift into unrelated text (we call this \emph{derailing}). RL training under the chat template quickly removes this damage, and that repair is counted as an RL gain. We make this precise with a simple three-part split of any reported gain: the base model's prompt penalty, the \emph{fair gain} measured when both models see the same neutral prompt, and the trained model's remaining prompt effect. Across six Qwen base models (1.5B--8B), the chat template lowers accuracy by 11--26 points under the sampling settings used in training. In matched training runs on Qwen3-1.7B-Base that differ only in the prompt, entropy (a measure of how unsure the model is about its next word) falls about four times as much with the chat template, mostly early in training while the derailing disappears. In two of four public RL checkpoints covered by a rule we fixed in advance, both from the Oat-Zero family, the base model's prompt penalty is at least half of the gain under the training prompt. A fifth checkpoint, whose training prompt we had to infer, also passes this mark. For Oat-Zero-1.5B, the penalty equals 69\% of a 38.8-point gain, and the fair gain is 12.0 points. The effect is small with few-shot prompts, on very hard benchmarks, and for checkpoints trained with a less damaging prompt. We recommend reporting results under a shared neutral prompt next to the training prompt.
\end{abstract}

\section{Introduction}
\label{sec:intro}

Reinforcement learning with verifiable rewards (RLVR) teaches a language model by letting it answer problems with checkable answers, such as math problems, and rewarding the correct answers~\citep{shao2024deepseekmath,guo2025deepseekr1}. Many open RLVR projects start from a \emph{base model}: a model that has read a lot of text but was never trained to follow a conversation. Even so, they often wrap each problem in a \emph{chat template}, the special markers that chat models use to separate the system message, the user, and the assistant. The reported improvement is then the trained model's accuracy minus the base model's accuracy, both measured with this chat template.

\begin{figure*}[t]
\centering
\includegraphics[width=\textwidth]{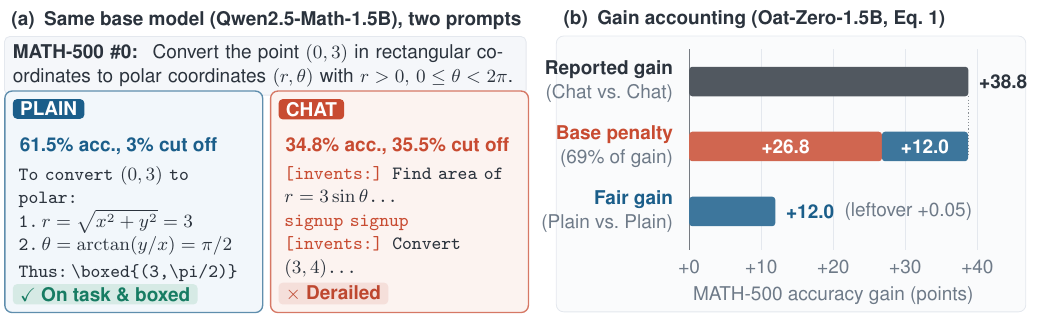}
\caption{The problem in one picture. (a)~The same base model (Qwen2.5-Math-1.5B) on the same MATH-500 problem. With the plain prompt (blue) it solves the problem and boxes the answer. With the chat template (red) it drifts into invented problems and web-page text. Over all 500 problems, accuracy falls from 61.5\% to 34.8\%. (b)~What this does to a reported RL gain. Oat-Zero-1.5B gains 38.8 points over its base model when both are tested with the chat template. Only 12.0 points remain when both are tested with the plain prompt (the \emph{fair gain}). The other 26.8 points (69\%) equal the base model's prompt penalty, which the trained model no longer shows.}
\label{fig:teaser}
\end{figure*}

This comparison has a hidden problem. The chat template is unfamiliar to the base model, and it can damage the base model's answers before any training happens. Figure~\ref{fig:teaser}a shows one MATH-500 problem. With a plain prompt (the problem followed by ``put your final answer in a box''), Qwen2.5-Math-1.5B solves it. With the chat template, the same model starts inventing unrelated problems and copying web-page fragments. Over the whole benchmark, the chat template costs this model \QTwoBaseLoss{} accuracy points (61.5\% plain vs.\ 34.8\% chat).

If RL training simply teaches the model to stop derailing under the chat template, the measured ``gain'' will include this repair, even though the model has not become better at math. Figure~\ref{fig:teaser}b shows this for a public checkpoint, \mbox{Oat-Zero-1.5B}~\citep{liu2025understanding}. Under the chat template it gains 38.8 points over its base model. When both models see the same plain prompt, the gain is 12.0 points. The base model's prompt penalty equals about 69\% of the headline number.

Earlier work noticed that chat templates and prompt formats can hurt Qwen base models and change measured RL gains~\citep{liu2025understanding,wu2025reasoning,chilaka2026passk}. What is missing is a measurement of how the damage arises, what RL training does to it, and how much of a reported gain it accounts for. We ask three questions:
\begin{enumerate}
\item \textbf{Does the chat template alone break base models, and how?} Yes. In all six Qwen base models we tested (1.5B to 8B parameters), it lowers MATH-500 accuracy by 11--26 points under the sampling settings used in training. On our two main models, two raters judged \HumanMainFlaggedPct{} of the flagged excerpts on which they reached a decision as off-task, against \HumanMainCleanPct{} of the unflagged ones (Section~\ref{sec:derail}).
\item \textbf{What changes early in RL training?} In training runs that differ only in the prompt, derailing declines early in chat training. Most of the large early entropy drop is gone when the derailed text is cut out. Chat training closes the gap between the two prompts; plain training largely keeps it (Section~\ref{sec:matched}).
\item \textbf{How much of a reported gain is only repair?} We split every gain into repair and fair gain with an exact formula. In two of four pre-registered public checkpoints, and in a fifth with an inferred training prompt, the base model's prompt penalty is at least half of the gain under the training prompt (Section~\ref{sec:accounting}).
\end{enumerate}
We also report where the effect is small and which of our pre-registered predictions failed (Section~\ref{sec:prereg}). Our advice is short: \emph{alongside the training prompt, report results under a shared neutral prompt.}

\section{Background: Terms Used in This Paper}
\label{sec:background}

Table~\ref{tab:terms} explains the terms we use. Two of them need a short note. \emph{Entropy} measures how unsure the model is about its next word; confident writing has low entropy, and high entropy can accompany rambling or topic changes, but can also occur in on-task reasoning. RL training usually lowers entropy, and earlier work reads this ``entropy collapse'' as the model losing diversity~\citep{cui2025entropy}. We ask whether some of that drop has a simpler cause: the model stops derailing.

\begin{table}[t]
\centering
\small
\setlength{\tabcolsep}{3pt}
\begin{tabular}{@{}p{0.27\columnwidth}p{0.69\columnwidth}@{}}
\toprule
Term & Meaning in this paper \\
\midrule
Base model & Pretrained model, not trained to chat \\
RLVR & RL that rewards an answer only if it is correct \\
\plain{} prompt & Problem + ``reason step by step, and put the final answer in \texttt{\textbackslash boxed\{\}}'' \\
\chat{} template & The same instruction in a chat ``system'' message, the problem in a ``user'' message \\
Derailing & An answer drifts into unrelated text (new problems, fake dialogue, web residue) \\
Entropy & How unsure the model is about the next token (in nats) \\
Prompt penalty & Base accuracy with \plain{} minus base accuracy with \chat{} \\
Fair gain & Trained minus base, both tested with \plain{} \\
Repair & Reported gain minus fair gain \\
\bottomrule
\end{tabular}
\caption{Glossary. All accuracies are on MATH-500 unless stated otherwise and are in percentage points.}
\label{tab:terms}
\end{table}

\section{Method: How We Measure the Effect}
\label{sec:setup}

\begin{figure*}[t]
\centering
\includegraphics[width=\textwidth]{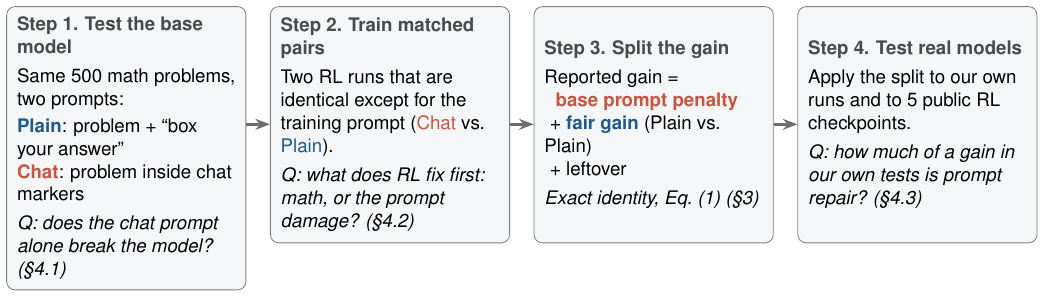}
\caption{Workflow of the study. Each step answers one question and feeds the next one. Step~3 turns a reported gain into ``repair'' plus ``fair gain'' (Equation~\ref{eq:accounting}), and Step~4 applies this to our own runs and to public RL checkpoints.}
\label{fig:workflow}

\bigskip
\includegraphics[width=\textwidth]{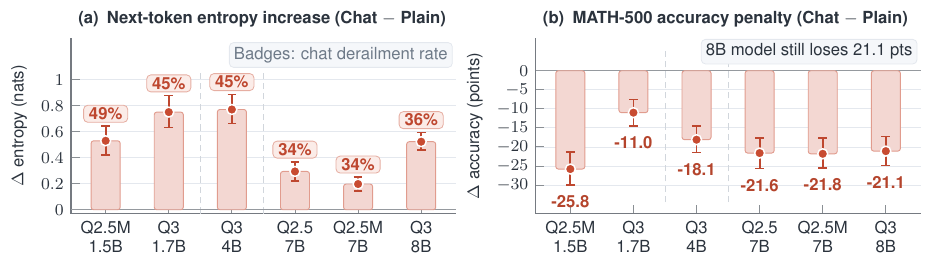}
\caption{The chat template hurts every Qwen base model we tested. Each bar is \chat{} minus \plain{} for one untrained model, with \Confidence{} intervals (entropy protocol: 2 answers per problem at temperature 1, Section~\ref{sec:setup}). (a)~\chat{} makes the model more unsure (higher entropy); the badges give the share of \chat{} answers flagged as derailed. (b)~\chat{} lowers MATH-500 accuracy by 11 to 26 points, including for the 7B and 8B models. Model names: Q2.5M = Qwen2.5-Math, Q2.5 = Qwen2.5, Q3 = Qwen3. (The 1.5B value, 25.8, differs slightly from the 26.75 of the standard protocol in Figure~\ref{fig:teaser}.)}
\label{fig:scale}
\end{figure*}

Figure~\ref{fig:workflow} shows our four steps.

\paragraph{Prompts.} Our two main prompts carry the same words and differ only in layout (Table~\ref{tab:prompts}). \plain{} writes the problem and then the instruction. \chat{} copies the template used by common Qwen RL projects: the instruction sits in a chat ``system'' message and the bare problem in a ``user'' message, separated by special marker tokens. To find which part of \chat{} causes the damage, we also test four in-between prompts and, in Appendix~\ref{app:prompts}, chat markers written as ordinary text.

\begin{table}[t]
\centering
\small
\setlength{\tabcolsep}{3pt}
\begin{tabular}{@{}p{0.30\columnwidth}p{0.66\columnwidth}@{}}
\toprule
Prompt & What changes compared with the row above \\
\midrule
\plain & Problem + instruction; no chat markers \\
\roles & Adds the words \texttt{User:} / \texttt{Assistant:} \\
ChatML user & Uses real chat marker tokens; instruction still next to the problem \\
ChatML system & Adds ``You are a helpful assistant.'' as a system message \\
Instruction in both & Instruction in the system and the user message \\
\chat & Instruction only in the system message \\
\bottomrule
\end{tabular}
\caption{From plain to chat, one change at a time. The top row is the neutral prompt and the bottom row is the standard chat template of Qwen RL projects. Exact strings are in Appendix~\ref{app:prompts}.}
\label{tab:prompts}
\end{table}

\paragraph{Splitting a reported gain.} Write $A_M(P)$ for the accuracy of model $M$ under prompt $P$. Let ``RL'' be a model trained with prompt $P$ from a base model ``Base''. The usual reported gain is $A_{\mathrm{RL}}(P)-A_{\mathrm{Base}}(P)$. Adding and subtracting the same two quantities gives an exact identity:
\begin{align}
\underbrace{A_{\mathrm{RL}}(P)-A_{\mathrm{Base}}(P)}_{\text{reported gain}}
&=\underbrace{A_{\mathrm{Base}}(\plain)-A_{\mathrm{Base}}(P)}_{\text{prompt penalty of the base}} \nonumber\\
&\;+\underbrace{A_{\mathrm{RL}}(\plain)-A_{\mathrm{Base}}(\plain)}_{\text{fair gain}} \nonumber\\
&\;+\underbrace{A_{\mathrm{RL}}(P)-A_{\mathrm{RL}}(\plain)}_{\text{leftover}}.
\label{eq:accounting}
\end{align}
Each part has a plain meaning. The \emph{prompt penalty} is how much prompt $P$ hurts the untrained model. The \emph{fair gain} compares both models on equal terms, under the same neutral prompt. The \emph{leftover} is whether the trained model still prefers one prompt. We call \emph{repair} the reported gain minus the fair gain (penalty plus leftover). Because this is simple arithmetic, the three parts always add up to the reported gain. The split shows where a gain appears, not what caused it. For Oat-Zero-1.5B: $38.75 = 26.75 + 11.95 + 0.05$.

The fair gain is only meaningful if \plain{} is fair to the trained model, so we check that the leftover is close to zero (Section~\ref{sec:accounting}). Appendix~\ref{app:theory} works through an idealized case that shows when removing off-task answers changes accuracy and entropy.

\begin{figure*}[t]
\centering
\includegraphics[width=\textwidth]{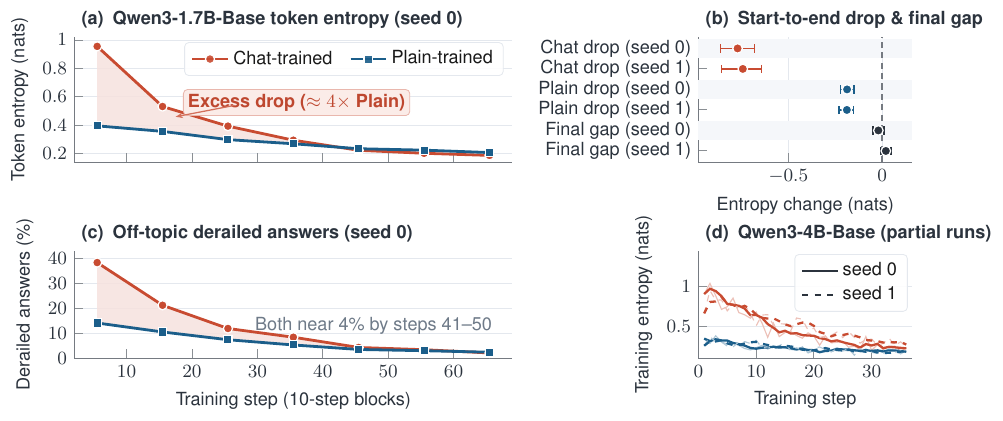}
\caption{Chat-trained models lose much more entropy, mostly while derailing disappears. Matched GRPO runs on Qwen3-1.7B-Base that differ only in the training prompt (red: \chat{}, blue: \plain{}). (a)~Token entropy during training, averaged over 10-step blocks. The chat run starts much higher and falls onto the plain run; the shaded area is the extra drop. (b)~Total entropy drop and final gap for two training seeds: the chat drop is about four times the plain drop, and no final entropy gap is detected. (c)~Share of derailed answers: about 38\% at the start of chat training, near 4\% by steps 41--50, like the plain run. (d)~Two partial runs on Qwen3-4B-Base (3-step moving averages) show the same pattern.}
\label{fig:collapse}
\end{figure*}

\begin{figure*}[t]
\centering
\includegraphics[width=\textwidth]{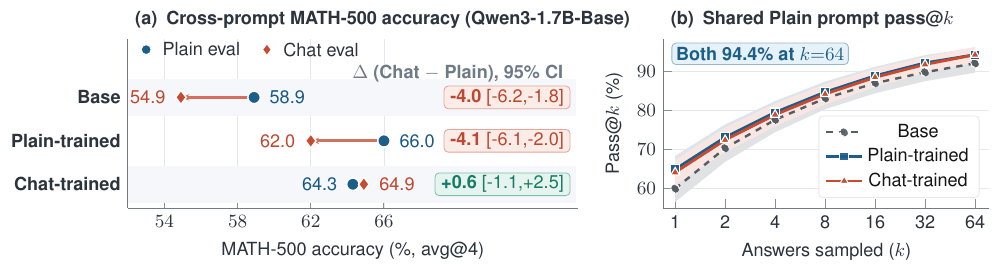}
\caption{Chat training fixes the chat template; plain training does not. Qwen3-1.7B-Base, seed~0. (a)~Each model tested with both prompts (standard protocol). The base model loses 4 points under \chat{}. The plain-trained model keeps this loss; the chat-trained model closes it to $+0.6$. (b)~Tested on equal terms with \plain{}, the two trained models give almost the same pass@$k$ curve (chance of at least one correct answer in $k$ tries) and both reach 94.4\% at $k=64$. The chat-trained model in panel~b is a separate run with the same recipe and seed, because the one in panel~a has no 64-answer test. Shaded bands are \Confidence{} intervals.}
\label{fig:specific}
\end{figure*}

\begin{figure*}[t]
\centering
\includegraphics[width=0.96\textwidth]{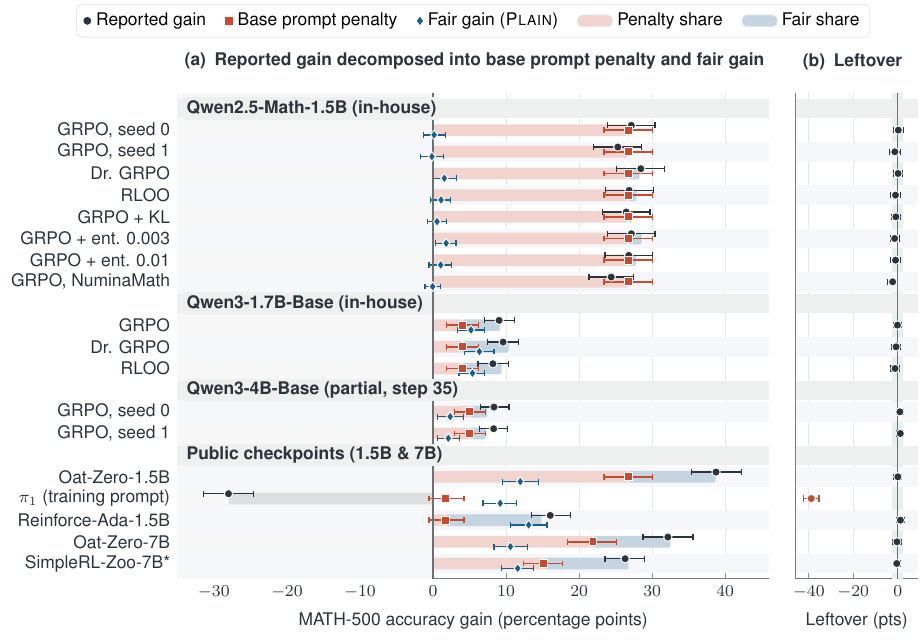}
\caption{Splitting each reported gain into base prompt penalty and fair gain (Equation~\ref{eq:accounting}, MATH-500, standard protocol). Rows: eight Qwen2.5-Math runs, three Qwen3-1.7B algorithms, two partial Qwen3-4B runs (step 35), and five public checkpoints (* = training prompt inferred). (a)~Red: the base model's prompt penalty. Blue: the fair gain under \plain{}. Whiskers are \Confidence{} intervals. For Qwen2.5-Math, nearly the whole gain is repair. (b)~The leftover stays within $\pm 2.5$ points except for $\pi_1$, whose result depends strongly on the test setup (see text).}
\label{fig:accounting}
\end{figure*}

\paragraph{Models, data, and training.} We study six Qwen base models from 1.5B to 8B parameters~\citep{qwen25mathreport,qwen25report,qwen3report}. For our own training we use Qwen2.5-Math-1.5B and Qwen3-1.7B-Base. Each run trains a rank-\LoRARank{} LoRA adapter~\citep{hu2022lora} for \TrainSteps{} steps on \RecipeTrainProblems{} MATH training problems (levels \RecipeMathLevels{}), with GRPO~\citep{shao2024deepseekmath}, Dr.~GRPO~\citep{liu2025understanding} or RLOO~\citep{ahmadian2024back}. The reward is 1 for a correct boxed answer and 0 otherwise. In a \emph{matched pair}, the two runs share every setting and differ only in the prompt. Appendix~\ref{app:setup} lists all settings, and Appendix~\ref{app:experiments} lists every experiment.

\paragraph{Measurement.} We test on MATH-500~\citep{hendrycks2021math,lightman2023verify}. An answer is correct if its last boxed expression is mathematically equal to the reference. Unless stated otherwise we use the \emph{standard protocol}: \MainAnswers{} answers per problem at temperature \MainTemp{}, with at most \MainTokens{} tokens. To match how answers are sampled during training, entropy is measured with the \emph{entropy protocol}: \EntropyAnswers{} answers at temperature \EntropyTemp{}, with at most \EntropyTokens{} tokens. Numbers in brackets are \Confidence{} confidence intervals. Evaluation accuracy intervals use paired problem bootstraps, so both models are always compared on the same problems; training-curve intervals resample rollout prompts within steps. Neither includes training-seed variation.

\paragraph{Detecting derailing.} Reading every answer is impossible, so we use a simple automatic flag: an answer is \emph{derailed} if some window of \DerailWindow{} consecutive tokens has mean entropy above \DerailThreshold{} nats. Section~\ref{sec:derail} checks this flag against human judgement.

\section{Results}
\label{sec:results}

\subsection{The chat template breaks the base model}
\label{sec:derail}

\paragraph{The damage is large at every size.} Figure~\ref{fig:scale} compares \chat{} with \plain{} on six base models. \chat{} always raises entropy (by \ScaleEntropyRange{} nats) and lowers accuracy (by \ScaleAccuracyRange{} points) under the entropy protocol. Larger models are not protected: the 7B and 8B models still lose 21--22 points.

\paragraph{What a derailed answer looks like.} Across the six models, \ChatDerailRange{} of \chat{} answers are flagged as derailed, and most of their uncertainty (\ChatEntropyAfterRange{} of total entropy) comes after the point where they derail. The model invents new questions, opens fake dialogue turns, switches languages, repeats phrases, or prints web-page text (Figure~\ref{fig:teaser}a; Appendix~\ref{app:derail}).

\paragraph{Humans agree with the automatic flag.} An entropy threshold is only a rough signal, so two raters read \HumanWindowCount{} short excerpts without knowing which ones the flag had marked. On our two main models, they judged \HumanMainFlaggedPct{} of flagged excerpts (\HumanMainFlaggedD{}, leaving out two they could not settle) as off-task, against only \HumanMainCleanPct{} of unflagged ones (\HumanMainCleanD{}); initial independent agreement was \HumanFirstAgree{} (Cohen's $\kappa=\HumanFirstKappa{}$), and after revising the labeling rule and revisiting disagreements, $\kappa$ was \HumanAdjudKappa{}. The flag missed many off-task excerpts on a general-purpose model (Qwen2.5-1.5B), so derail rates for models other than our two main ones are rough.

\paragraph{Which part of the template causes it.} Walking down Table~\ref{tab:prompts} one change at a time (Appendix~\ref{app:derail}), plain-text \texttt{User:}/\texttt{Assistant:} labels do little harm. Chat-style formatting does much of the damage. Even when the chat markers are written as ordinary text, Qwen2.5-Math accuracy falls by 15.2 points; with the real marker tokens, and the instruction still next to the problem, it falls by 16.6. Removing the instruction from the user message raises entropy, and adding a system copy of the instruction lowers Qwen2.5-Math accuracy by 11.2 points. Both the chat formatting and the placement of the instruction matter.

\paragraph{Many chat answers hit the length limit.} Under \chat{}, \StopQTwoChatTrunc{} of Qwen2.5-Math-1.5B answers hit the length limit, against \StopQTwoBasePlainTrunc{} under \plain{}. Giving them 50\% more room does not help: the penalty stays at 27.0 points, and 645 of the 711 answers capped at 2,048 tokens remain capped at 3,072 (Appendix~\ref{app:stopping}).

\subsection{Derailing declines early in RL training}
\label{sec:matched}

If \chat{} makes the base model derail, rewarding only correct answers should quickly push the derailing out. This gives two predictions, which we test with matched pairs: chat-trained models should lose extra entropy early, and the fix should work only for the chat template.

\paragraph{Prediction 1: a larger early entropy drop.}\label{sec:entropy} Figure~\ref{fig:collapse} confirms it. Over \TrainSteps{} steps on Qwen3-1.7B-Base, entropy falls by 0.77 nats (seed~0) and 0.74 (seed~1) with \chat{}, about four times the 0.19 drop with \plain{}. Yet no final entropy gap is detected (final gaps $-0.02$ and $+0.02$ nats). The share of derailed answers follows the same path, from about 38\% to about 4\% (Figure~\ref{fig:collapse}c). Qwen2.5-Math-1.5B and partial Qwen3-4B runs behave the same way.

To check how much of the extra drop sits inside derailed text, we cut each training answer at the point where it derails and recompute the drop. The chat runs then keep only \ChatCutPercentRange{} of their entropy drop, while the plain runs keep \PlainCutPercentRange{}. This fits the idea that much of the chat drop is the derailed text going away (Appendix~\ref{app:entropy}). It is not a clean causal test: cutting also changes answer length and removes later on-task text if an answer recovers.

One prediction failed. We had pre-registered that entropy would barely fall under \plain{}, but it fell by 0.19 nats. Entropy thus declines during RL even without the template, which adds a larger drop on top.

\paragraph{Prediction 2: the fix depends on the training prompt.}\label{sec:specific} Figure~\ref{fig:specific}a tests each trained model with both prompts. The Qwen3 base model scores 4.0 points lower with \chat{} than with \plain{}. Training with \plain{} improves both prompts but keeps this 4-point gap (4.1). Training with \chat{} closes it (+0.6). Qwen2.5-Math shows the same pattern, much larger: a 26.75-point gap stays at 23.1 after plain training and closes to +0.2 after chat training.

Tested with the plain prompt and 64 answers, the two trained models are almost equally good (Figure~\ref{fig:specific}b, where the chat-trained model is a separate run with the same recipe and seed). Both reach 94.4\% at pass@64 (difference \QThreePassSixtyFourDiff{}). At pass@1 the chat-trained model is slightly behind (\QThreePassOneDiff{} points). On Qwen2.5-Math, the plain-trained model gains 3.1 points [$+2.5$,$+3.7$] at pass@1 over the base model and the chat-trained model 1.8 [$+1.3$,$+2.3$], a difference of 1.3 points [$+0.9$,$+1.7$]. Each comparison is one pair of runs.

\paragraph{The sampling settings matter.} At evaluation temperature \MainTemp{}, the Qwen3 base model loses only 4.0 points with \chat{}. Under training decoding (temperature 1, top-p 1, and a 1,536-token cap), the loss is 12.2 points. Under these settings, the chat-trained Qwen3 model's reported gain of 28.8 points splits into 14.9 fair gain and 14.0 repair.

\subsection{How much of a reported gain is repair?}
\label{sec:accounting}

We now apply Equation~\ref{eq:accounting} to our own runs and to public checkpoints (Figure~\ref{fig:accounting}, Table~\ref{tab:public}).

\paragraph{Our own runs.} For Qwen2.5-Math-1.5B, all eight runs trained from the base model (GRPO with two seeds, Dr.~GRPO, RLOO, KL penalty, two entropy bonuses, and NuminaMath data) report gains of 24.4 to 28.5 points under \chat{}. The base model's prompt penalty alone is 26.75 points, so the fair gains are only $-0.15$ to $+1.80$ points: almost the entire reported gain is repair. With 64 answers per problem, small fair gains do become measurable (Section~\ref{sec:specific}). For Qwen3-1.7B-Base, whose penalty is smaller (4.0 points), the fair gains are larger (5.2, 6.4 and 5.4 points for GRPO, Dr.~GRPO and RLOO) and repair is 2.8 to 3.9 points. On MATH-500, every in-house leftover is within 2.3 points of zero, so \plain{} is a fair yardstick there. This is not universal: on GSM8K, one Qwen2.5 run trained on NuminaMath has a leftover of \GsmQTwoNuminaResidual{} points (Appendix~\ref{app:accounting}).

\begin{table}[t]
\centering
\small
\setlength{\tabcolsep}{2.6pt}
\begin{tabular}{@{}lrrrr@{}}
\toprule
Checkpoint & Reported & Penalty & Fair & Share \\
\midrule
Oat-Zero-1.5B & 38.8 & 26.8 & 12.0 & \textbf{69\%} \\
Oat-Zero-7B & 32.2 & 21.9 & 10.6 & \textbf{68\%} \\
SimpleRL-Zoo-7B* & 26.3 & 15.2 & 11.6 & 58\% \\
Reinforce-Ada & 16.1 & 1.8 & 13.1 & 11\% \\
$\pi_1$ & \multicolumn{4}{c}{depends on the test setup (see text)} \\
\bottomrule
\end{tabular}
\caption{Five public RL checkpoints (MATH-500, points). \emph{Reported}: gain under the checkpoint's own training prompt. \emph{Penalty}: the base model's loss under that prompt. \emph{Fair}: gain when both use \plain{}. \emph{Share}: penalty divided by reported gain. Bold: the pre-registered rule is met (share $\ge$ 50\% and both intervals exclude zero). *Not part of the pre-registered set: tested later, with a training prompt inferred from released training data. It also passes the numerical mark. Intervals are in Appendix~\ref{app:accounting}.}
\label{tab:public}
\end{table}

\paragraph{Public checkpoints.} To avoid picking convenient examples, we fixed a rule in advance: a checkpoint ``counts'' if the base model's prompt penalty is at least half of the reported gain and both intervals exclude zero. Two of the four registered checkpoints meet it, both from the Oat-Zero family (Table~\ref{tab:public}). These are our own evaluations, not the original papers' published gains, and the shares are accounting ratios, not causal fractions. Oat-Zero-1.5B and Oat-Zero-7B~\citep{liu2025understanding} have shares of 69\% and 68\%. We later added SimpleRL-Zoo-7B~\citep{zeng2025simplerl}, trained by a different group. Its share is 58\%, but we report it separately because its model card does not state the training prompt, which we inferred from released training data.

Two registered checkpoints do not meet the rule. Reinforce-Ada~\citep{xiong2025reinforceada} puts the boxed-answer instruction in \emph{both} the system and the user message. Its base model loses only 1.8 points with this prompt, so almost all of its 16.1-point gain is fair gain. $\pi_1$, the One-Shot-RLVR model trained on a single example~\citep{wang2025oneshot}, uses the same prompt, but its result depends heavily on how it is tested: it scores 28.0 points below its base model in our standardized test, where 55\% of its answers hit the length limit, yet 35.0 points above it under the standard chat template (Appendix Table~\ref{tab:pi1}). So inflation depends on the exact prompt, and our two-of-four count is not a rate for public RLVR in general.

\section{Where the Effect Is Small, and What Failed}
\label{sec:prereg}

We found four limits of the effect, and we report every pre-registered test, including the ones that failed (Table~\ref{tab:prereg}).

\paragraph{Few-shot prompts.} Showing four worked examples before the problem mostly removes the damage: the Qwen3 penalty becomes $-0.15$ points and the Qwen2.5-Math penalty 2.55 points. Among non-Qwen base models, OLMo-2-1124-7B shows a 3.25-point penalty under the strict grader, but targeted free-form rescoring makes that difference unresolved (Appendix~\ref{app:crossfamily}).

\paragraph{Very hard benchmarks.} Repair needs room to repair. On AIME 2024 and 2025, where the base model solves almost nothing, the penalty is about zero (1.0 and 0.0 points). On AMC 2023, where the base model does better, it returns (9.5 points; Appendix~\ref{app:competition}).

\paragraph{A less damaging prompt.} The Reinforce-Ada prompt lowers base accuracy by only 1.8 points. Repeating the instruction does not guarantee this: our own chat prompt with the instruction in both messages costs 34.35 points.

\paragraph{A held-out prompt test with little power.} We fitted a line from prompt penalty to repair using four training prompts and locked a prediction for a fifth prompt before training it. It predicted 1.7 points of repair; we observed 0.6, a miss of 1.2 points, inside our pre-registered 3-point tolerance. This test is weak: the fifth prompt cost the base model only 2.4 points, too little to tell ``no repair'' from ``full repair''. The matching entropy prediction overshot.

\begin{table}[t]
\centering
\small
\setlength{\tabcolsep}{3pt}
\begin{tabular}{@{}p{0.45\columnwidth}p{0.15\columnwidth}p{0.34\columnwidth}@{}}
\toprule
Pre-registered test & Result & Note \\
\midrule
Chat runs lose extra entropy & held & both seeds \\
No entropy drop under \plain{} & failed & dropped 0.19 nats \\
\roles{} run sits between & held & ordering as predicted \\
Same pattern at Qwen3-4B & held & partial runs \\
Held-out prompt: accuracy & weak & low power \\
Held-out prompt: entropy & missed & overshot \\
Half-gain rule, public models & 2 of 4 & both Oat-Zero \\
$\pi_1$ prompt & negative & setup-dependent \\
Early lag of chat training & below bar & 1.9 vs.\ 3-pt bar \\
Qwen2.5 early lag & unclear & no headroom \\
\bottomrule
\end{tabular}
\caption{Every pre-registered test and its outcome. We fixed these tests and thresholds before running the evaluations they concern. ``Held'' means the prediction was confirmed. ``Early lag'' is plain-trained minus chat-trained accuracy under \plain{}, averaged over steps 10 and 20. Details are in Appendix~\ref{app:heldout}.}
\label{tab:prereg}
\end{table}

\section{What We Recommend}
\label{sec:discussion}

Three inexpensive habits would make this inflation visible when RL starts from a base model:
\begin{enumerate}
\item \textbf{Report a shared neutral prompt next to the training prompt.} Give the three parts of Equation~\ref{eq:accounting}, which needs one extra evaluation of the base and trained models.
\item \textbf{Publish the exact prompt string, tokenizer version and stop tokens.} Wording and layout matter: the Qwen2.5-Math penalty is 26.75 points with the Oat-Zero prompt and 1.75 with the Reinforce-Ada prompt.
\item \textbf{Compare entropy curves with a run that uses no chat template} before reading an early entropy drop as a loss of diversity.
\end{enumerate}

\section{Related Work}
\label{sec:related}

\paragraph{Templates and RLVR evaluation.} \citet{liu2025understanding} showed that the Qwen2.5-Math chat template lowers base accuracy and that RL recovers it, and released Oat-Zero. \citet{wu2025reasoning} found that the official chat template lowers the accuracy of Qwen2.5 base models, \citet{chilaka2026passk} reduced the MATH-500 gain of one training seed from 36.5 to 12.3 points by choosing each model's prompt and temperature on separate calibration data, and \citet{lyu2026same} measured how answer extraction changes reported gains. Accounting for prompt effects and re-testing public checkpoints are therefore not new ideas. What we add is human validation of the derailing, matched training runs that change only the prompt, and an exact split applied to five public checkpoints.

\paragraph{Does RL add new skills?} Other work asks whether RLVR teaches new abilities or mostly sharpens existing ones~\citep{yue2025does,shao2025spurious,yang2026kernel,zhou2026boundary,sun2026base}. The prompt penalty should be removed before reading a gain either way.

\paragraph{Entropy during RL.} \citet{cui2025entropy} linked entropy collapse to performance saturation without a template-free control, \citet{deng2025decomposing} linked early entropy reduction to fewer formatting errors, irrelevant outputs, and other faulty responses, and \citet{wang2025beyond} studied high-entropy tokens. \citet{li2026ledger} splits the measured entropy change into two parts, one of which comes from the model visiting different text as it learns; that part carries over 90\% of the drop in the first 100 steps of every three-seed run. Our matched runs fit this result and suggest one concrete source under a chat template: the derailing going away.

\section{Limitations and Conclusion}
\label{sec:conclusion}

\paragraph{Limitations.} We trained only Qwen models; the non-Qwen base models we screened were too weak without examples, and with four examples their penalties were small or unresolved. MATH-500 may overlap with pretraining data; \citet{wu2025reasoning} report evidence of this for Qwen2.5. Two members of the study team, not outside annotators, rated the excerpts. Most runs use one or two seeds, the Qwen3-4B runs are partial, and our intervals do not include seed-to-seed variation. Some of our Qwen2.5-Math and Qwen3 runs also appear in our companion paper, \emph{When RLVR Sharpens and SFT Expands}. More details are in Appendix~\ref{app:limits}.

\paragraph{Conclusion.} A chat template can break a base model before RL starts. RL then repairs the break, and the usual comparison counts the repair as a gain. For Qwen math models on MATH-500, the repair can be most of the reported gain, and much of the early entropy drop under the chat template sits in derailed text. The effect depends on the prompt, the benchmark, and the few-shot setup, so it is not a reason to doubt all RLVR gains. One extra evaluation under a shared neutral prompt makes the difference visible.

\section*{Ethical Statement}

This work involves no personal data; the only human input is from two study-team raters. The main risk is over-reading our results as ``RL gains are fake''; our tests show positive fair gains in every public checkpoint where the setup is clear, and we state the limits and every failed test. Generative AI assisted with writing and editing; the authors checked all results, numbers and citations.

\label{sec:body-end}
\bibliography{refs}

\appendix
\raggedbottom

\section*{Technical Appendix}
\label{app:pdf-start}
\noindent\textbf{Derail, Then Repair: How a Chat Template Inflates Reported RL Gains in Math Language Models}

\section{Overview of the Appendix}
\label{app:overview}

The appendix follows the order of the main text. Appendix~\ref{app:prompts} gives every prompt string, because the prompt is the main experimental variable, and Appendix~\ref{app:setup} gives the training and evaluation settings. Appendices~\ref{app:derail}--\ref{app:stopping} support the mechanism: the format ablation, the human validation of the detector, the entropy censoring analysis, and the stopping controls. Appendices~\ref{app:accounting}--\ref{app:crossfamily} support the accounting and its scope: every accounting row, the public-checkpoint protocol checks, the competition benchmarks, and the cross-family screens. Appendix~\ref{app:heldout} details the held-out prompt test, Appendix~\ref{app:theory} gives an idealized two-mode model, Appendix~\ref{app:limits} expands the limitations, and Appendix~\ref{app:experiments} lists every experiment. Table~\ref{tab:claimmap} maps each claim in the main text to its evidence.

\begin{table}[tb]
\centering
\small
\setlength{\tabcolsep}{2pt}
\begin{tabular}{@{}>{\raggedright\arraybackslash}p{0.44\columnwidth}>{\raggedright\arraybackslash}p{0.22\columnwidth}>{\raggedright\arraybackslash}p{0.26\columnwidth}@{}}
\toprule
Claim & Main text & Appendix \\
\midrule
The chat template damages \ScaleModels{} Qwen bases & Figure~\ref{fig:scale} & Tables~\ref{tab:scale}, \ref{tab:human-validation} \\
Markers and instruction placement both contribute & Section~\ref{sec:derail} & Figure~\ref{fig:trigger}, Table~\ref{tab:trigger} \\
Most of the Qwen2.5-Math penalty sits in capped answers & Section~\ref{sec:derail} & Tables~\ref{tab:stopping}, \ref{tab:stopping-denoms} \\
Four-shot prompts largely protect other families & Section~\ref{sec:derail} & Tables~\ref{tab:cross-family}, \ref{tab:cross-family-fourshot} \\
Extra chat entropy drop is located in derailed text & Figure~\ref{fig:collapse} & Appendix~\ref{app:entropy} \\
Repair follows the training prompt & Figure~\ref{fig:specific} & Tables~\ref{tab:qwen3-completion}, Appendix~\ref{app:entropy} \\
Reported gains split into penalty, fair gain, residual & Figure~\ref{fig:accounting} & Tables~\ref{tab:accounting}, \ref{tab:gsm-accounting} \\
Two of four pre-registered public pairs meet the half-gain criterion & Section~\ref{sec:accounting} & Tables~\ref{tab:accounting}, \ref{tab:pi1} \\
The effect fades on near-floor benchmarks & Section~\ref{sec:accounting} & Table~\ref{tab:competition} \\
The held-out test is underpowered & Table~\ref{tab:prereg} & Figure~\ref{fig:heldout}, Appendix~\ref{app:heldout} \\
\bottomrule
\end{tabular}
\caption{Where each main-text claim is supported.}
\label{tab:claimmap}
\end{table}

\section{Prompts}
\label{app:prompts}

\begin{table*}[tb]
\centering
\small
\setlength{\tabcolsep}{3pt}
\begin{tabular}{@{}>{\raggedright\arraybackslash}p{0.11\textwidth}>{\raggedright\arraybackslash}p{0.24\textwidth}>{\raggedright\arraybackslash}p{0.36\textwidth}>{\raggedright\arraybackslash}p{0.23\textwidth}@{}}
\toprule
Prompt & Models & Training or evaluation use & Stop tokens \\
\midrule
\plain & Main Qwen bases; four non-Qwen controls; public pairs & Matched-prompt and early-lag training; shared evaluation for accounting and completion; neutral-prompt public-checkpoint comparisons. & Default EOS. \\
\roles & Qwen bases and public pairs & Plain-text-roles training control; format-trigger and public-checkpoint evaluations. & Default EOS. \\
ChatML text & Qwen2.5-Math-1.5B; Qwen3-1.7B-Base & Evaluation-only format ablation. & Default EOS. \\
ChatML user & Qwen3-1.7B-Base & Held-out-prompt training and evaluation. & Default EOS; stop sensitivity adds \texttt{<|im\_end|>} and \texttt{<|endoftext|>}. \\
ChatML system & Qwen3-1.7B-Base & Held-out-prompt training and evaluation. & Default EOS; stop sensitivity adds both tokens. \\
Instruction in both & Main Qwen bases & Evaluation-only instruction-placement ablation. & Default EOS. \\
\chat & Main Qwen bases; Oat-Zero-1.5B/7B; $\pi_1$ & Main chat-prompt training; scale, accounting, completion, stopping, and public-checkpoint evaluations. & Default EOS; stop sensitivity adds \texttt{<|im\_end|>} (\ImEndTokenId{}) and \texttt{<|endoftext|>} (\EosTokenId{}). \\
SimpleRL training & Qwen2.5-Math-7B; SimpleRL-Zoo-7B & Public-checkpoint accounting under the inferred training prompt. & Default EOS. \\
Model-specific chat & Llama-3.2-1B; SmolLM2-1.7B; DeepSeek-Math-7B-Base; OLMo-2-1124-7B & Evaluation-only non-Qwen controls. & Model EOS tokens. \\
$\pi_1$ training prompt & Qwen2.5-Math-1.5B; $\pi_1$; Reinforce-Ada & Public-checkpoint training prompt and protocol comparison. & Default EOS; stop sensitivity adds both tokens shown above. \\
\bottomrule
\end{tabular}
\caption{Summary of prompt formats used across experiments. ``Default EOS'' means generation terminates only at the model's standard end-of-sequence token without additional stop tokens.}
\label{tab:prompt-map}
\end{table*}

Prompts are the main experimental variable; Table~\ref{tab:prompt-map} indexes where each prompt format is used. This section gives the exact rendered strings used across our Qwen and public-checkpoint evaluations; for the \NonQwenControlsLower{} zero-shot non-Qwen format-ablation controls (evaluated under the entropy protocol; distinct from the expanded six-model standard-protocol cross-family screen in Appendix~\ref{app:crossfamily}), we specify the tokenizer templates applied rather than model-specific control tokens. A line break in a box denotes a newline character, and an indented continuation line is only a visual wrap. Every ChatML generation prompt ends with a trailing newline after \texttt{assistant}, and \texttt{\{question\}} is substituted verbatim.

\par\medskip\noindent\begin{minipage}{\columnwidth}
\paragraph{\plain.} This prompt is used for both training and evaluation.
\begin{lstlisting}
{question}
Please reason step by step, and put your final answer within \boxed{}.
\end{lstlisting}
\end{minipage}\par\smallskip

\par\medskip\noindent\begin{minipage}{\columnwidth}
\paragraph{\roles.} This prompt adds plain-text speaker labels.
\begin{lstlisting}
User: {question}
Please reason step by step, and put your final answer within \boxed{}.

Assistant:
\end{lstlisting}
\end{minipage}\par\smallskip

\par\medskip\noindent\begin{minipage}{\columnwidth}
\paragraph{ChatML user.} The instruction stays inside the user turn.
\begin{lstlisting}
<|im_start|>user
{question}
Please reason step by step, and put your final answer within \boxed{}.<|im_end|>
<|im_start|>assistant
\end{lstlisting}
\end{minipage}\par\smallskip

\par\medskip\noindent\begin{minipage}{\columnwidth}
\paragraph{ChatML text.} The byte string is exactly the same as ChatML user:
\begin{lstlisting}
<|im_start|>user
{question}
Please reason step by step, and put your final answer within \boxed{}.<|im_end|>
<|im_start|>assistant
\end{lstlisting}
\end{minipage}\par\smallskip
The difference is tokenization: the markers are read as ordinary text pieces. This is an evaluation-only mechanism test, not a training prompt.

\par\medskip\noindent\begin{minipage}{\columnwidth}
\paragraph{ChatML system with a generic system turn.} The instruction remains in the user turn.
\begin{lstlisting}
<|im_start|>system
You are a helpful assistant.<|im_end|>
<|im_start|>user
{question}
Please reason step by step, and put your final answer within \boxed{}.<|im_end|>
<|im_start|>assistant
\end{lstlisting}
\end{minipage}\par\smallskip

\par\medskip\noindent\begin{minipage}{\columnwidth}
\paragraph{Instruction in both system and user turns.} This evaluation-only prompt separates instruction placement from the generic system text.
\begin{lstlisting}
<|im_start|>system
Please reason step by step, and put your final answer within \boxed{}.<|im_end|>
<|im_start|>user
{question}
Please reason step by step, and put your final answer within \boxed{}.<|im_end|>
<|im_start|>assistant
\end{lstlisting}
\end{minipage}\par\smallskip

\paragraph{Non-Qwen control chat prompts.} Llama-3.2-1B, SmolLM2-1.7B, DeepSeek-Math-7B-Base, and OLMo-2-1124-7B all use the corresponding Instruct model's tokenizer chat template (with the generation prompt appended) applied to the base weights. Each tokenizer receives the boxed-answer instruction as the system message and the problem as the user message, falling back to a single user turn containing the problem followed by the instruction if a template omits the system role. The \plain{} condition uses the plain string above, retaining each tokenizer's default beginning-of-sequence token.

\par\medskip\noindent\begin{minipage}{\columnwidth}
\paragraph{\chat.} Qwen2.5-Math-1.5B, Qwen2.5-Math-7B, and Qwen3-1.7B-Base use different tokenizer templates, but they render the same bytes for the messages used here:
\begin{lstlisting}
<|im_start|>system
Please reason step by step, and put your final answer within \boxed{}.<|im_end|>
<|im_start|>user
{question}<|im_end|>
<|im_start|>assistant
\end{lstlisting}
\end{minipage}\par\smallskip
The boxed-answer instruction is the system message, and the problem is the user message. The tokenizer end-of-sequence (EOS) token is \texttt{<|endoftext|>}.

\par\medskip\noindent\begin{minipage}{\columnwidth}
\paragraph{$\pi_1$ training prompt.} This is the byte-exact training prompt registered for One-Shot-RLVR $\pi_1$ and Reinforce-Ada.
\begin{lstlisting}
<|im_start|>system
Please reason step by step, and put your final answer within \boxed{}.<|im_end|>
<|im_start|>user
{question} Let's think step by step and output the final answer within \boxed{}.<|im_end|>
<|im_start|>assistant
\end{lstlisting}
\end{minipage}\par\smallskip

\par\medskip\noindent\begin{minipage}{\columnwidth}
\paragraph{SimpleRL-Zoo training prompt.} The model card is empty. We infer this string from the paper, released training data, and evaluation code; unlike the other public prompts, it is not confirmed by the model card.
\begin{lstlisting}
<|im_start|>system
You are a helpful assistant.<|im_end|>
<|im_start|>user
{question}
Please reason step by step, and put your final answer within \boxed{{}}.<|im_end|>
<|im_start|>assistant
\end{lstlisting}
\end{minipage}\par\smallskip

\par\medskip\noindent\begin{minipage}{\columnwidth}
\paragraph{One filled MATH-500 example.} Below is \chat{} for MATH-500 example~\QualUid{} rendered by the Qwen tokenizer template.
\begin{lstlisting}
<|im_start|>system
Please reason step by step, and put your final answer within \boxed{}.<|im_end|>
<|im_start|>user
Convert the point $(0,3)$ in rectangular coordinates to polar coordinates.  Enter your answer in the form $(r,\theta),$ where $r > 0$ and $0 \le \theta < 2 \pi.$<|im_end|>
<|im_start|>assistant
\end{lstlisting}
\end{minipage}\par\smallskip

\paragraph{Public-checkpoint sources.} Oat-Zero-1.5B and Oat-Zero-7B use the verified \chat{} string above. The training data of $\pi_1$ store one user message that combines the question and the $\pi_1$ instruction suffix, while the Qwen2.5-Math chat template inserts the default system turn. Reinforce-Ada uses the same system text and suffixed user text, reproducing the identical $\pi_1$ training prompt. The SimpleRL-Zoo prompt carries the inference caveat noted above.

The cross-family four-shot screen uses the same \FourShotExampleCount{} solved few-shot math examples (the Minerva four-shot prompt) either as plain text or as turns in each family's own chat template; Appendix~\ref{app:crossfamily} defines that intervention.

Training drops prompts above \RecipePromptTokens{} tokens. Evaluation first renders the selected prompt, measures its token length, and reserves at least \RecipePromptTokens{} prompt tokens. It then sets the model length to at least \RecipeEvalMinModelLen{} or to the measured prompt length plus the answer cap, whichever is larger.

\section{Experimental Setup}
\label{app:setup}

\begin{table*}[t]
\centering
\small
\setlength{\tabcolsep}{4pt}
\begin{tabular}{@{}p{0.17\textwidth}p{0.23\textwidth}p{0.23\textwidth}p{0.23\textwidth}@{}}
\toprule
Setting & GRPO & Dr. GRPO & RLOO \\
\midrule
Data & \multicolumn{3}{p{0.68\textwidth}}{MATH-lighteval levels \RecipeMathLevels{}: \RecipeTrainProblems{} problems. The NuminaMath replication uses \RecipeTrainProblems{} filtered problems.} \\
Base models & \multicolumn{3}{p{0.68\textwidth}}{Qwen2.5-Math-1.5B and Qwen3-1.7B-Base.} \\
Framework, precision, and hardware & \multicolumn{3}{p{0.68\textwidth}}{verl \VerlVersion{} with Fully Sharded Data Parallel (FSDP); 16-bit floating-point (fp16) computation on \RecipeGpuCount{} Tesla T4 GPUs; 32-bit floating-point (fp32) low-rank adaptation (LoRA) master weights and optimizer.} \\
Advantage & group mean and standard deviation & group mean; no standard-deviation normalization & reward minus the mean of the other seven answers \\
Loss aggregation & token mean & sequence mean of token sum divided by \RecipeResponseTokens{} & token mean \\
Prompts and answers per step & \multicolumn{3}{l}{\RecipePromptsPerStep{} prompts $\times$ \RecipeRolloutsPerPrompt{} answers = \RecipeAnswersPerStep{} answers} \\
Update batch & \multicolumn{3}{l}{mini-batch \RecipePromptsPerStep{} prompts; per-GPU micro-batch \RecipeMicroBatch{} answer; \RecipePPOEpochs{} proximal policy optimization (PPO) epoch} \\
Optimizer & \multicolumn{3}{l}{AdamW; learning rate \RecipeLearningRate{}; constant after \RecipeWarmup{} warm-up; gradient clip \RecipeGradientClip{}} \\
Policy clip; KL & \multicolumn{3}{l}{clip \RecipeClip{}; KL coefficient \RecipeKL{}; no KL in the reward} \\
Rollout & \multicolumn{3}{l}{temperature \RecipeRolloutTemp{}; top-$p$ \RecipeRolloutTopP{}; prompt cap \RecipePromptTokens{}; response cap \RecipeResponseTokens{}} \\
Adapter & \multicolumn{3}{l}{LoRA rank \LoRARank{}, alpha \RecipeLoRAAlpha{}, applied to all linear layers inside transformer blocks} \\
Length and seeds & \multicolumn{3}{l}{\TrainSteps{} steps; training seeds \RecipeMatchedSeeds{} for matched GRPO, seed \RecipeMainAlgorithmSeed{} for the main algorithm comparison} \\
\bottomrule
\end{tabular}
\caption{Training summary for the core RLVR algorithms. The primary GRPO, Dr. GRPO, and RLOO experiments use no Kullback--Leibler (KL) penalty and no entropy bonus.}
\label{tab:training-recipe}
\end{table*}

\begin{table*}[tb]
\centering
\small
\setlength{\tabcolsep}{3pt}
\begin{tabular}{@{}>{\raggedright\arraybackslash}p{0.18\textwidth}>{\raggedright\arraybackslash}p{0.78\textwidth}@{}}
\toprule
Component & Specification \\
\midrule
Models, hardware, and precision & Qwen2.5-Math-1.5B or Qwen3-1.7B-Base on two NVIDIA Tesla T4 GPUs (single node); frozen base weights and forward/backward passes in fp16 with scaled fp16 gradients; trainable LoRA master weights and AdamW states in fp32. \\
Parallelism, memory, and attention & Fully Sharded Data Parallel (FSDP) actor with gradient checkpointing enabled; parameter, optimizer, and activation offloading disabled; sequence unpadding, dynamic batching, and torch compilation disabled; PyTorch scaled dot-product attention for training and Triton attention backend for vLLM rollouts. \\
LoRA adapter & Rank \LoRARank{}, $\alpha=\RecipeLoRAAlpha{}$, applied to all linear projections inside transformer blocks (excluding the output head). \\
Optimizer and schedule & PyTorch AdamW with learning rate \RecipeLearningRate{}, $\beta=(0.9,0.999)$, $\epsilon=10^{-8}$, zero weight decay, and gradient norm clipping at \RecipeGradientClip{}; linear warm-up for 3 steps (\RecipeWarmup{} of \TrainSteps{}, rounded down), then constant learning rate for \TrainSteps{} optimizer steps. \\
Policy loss and KL & Clipped surrogate policy objective with symmetric lower and upper clip ratio \RecipeClip{}; zero entropy bonus coefficient; KL penalty disabled in both policy loss and reward (effective actor and reward KL coefficients \RecipeKL{}). \\
Batch and update & \RecipePromptsPerStep{} prompts per step $\times$ \RecipeRolloutsPerPrompt{} rollouts (\RecipeAnswersPerStep{} answers total); PPO mini-batch \RecipePromptsPerStep{} prompts; per-GPU micro-batch \RecipeMicroBatch{} answer; \RecipePPOEpochs{} on-policy PPO epoch; actor mini-batch shuffling disabled. \\
Rollout sampler and engine & vLLM with tensor parallelism 1, 45\% GPU memory allocation, CUDA graphs enabled (eager mode disabled), prefix caching enabled, at most 4,096 batched tokens and 256 concurrent sequences; $n=\RecipeRolloutsPerPrompt{}$ rollouts at temperature \RecipeRolloutTemp{}, top-$p$ \RecipeRolloutTopP{}, top-$k$ disabled ($-1$), repetition penalty 1.0; maximum prompt \RecipePromptTokens{} tokens and response \RecipeResponseTokens{} tokens (2,048 total). \\
Stopping and seeds & No added stop tokens; generation stops at EOS \texttt{<|endoftext|>} (ID \EosTokenId{}) or the response cap (\texttt{<|im\_end|>} appears in chat prompts but is not a training stop token). Training seed~0 (or seed~1 where noted) governs LoRA initialization, data order, FSDP, and the two rollout replica seeds (seed and seed $+1$). \\
Training data and loading & \RecipeTrainProblems{} MATH-lighteval problems (levels \RecipeMathLevels{}). The NuminaMath replication selects the first \RecipeTrainProblems{} survivors from a deterministically hashed 60,000-example pool (seed~0) across the Chinese K-12, Olympiads, AMC/AIME, and AoPS Forum subsets of NuminaMath-CoT after removing duplicates, exact or 13-word overlaps with MATH-500/GSM8K, figure/proof/multiple-choice items, missing/conflicting/long ($>$32 chars)/unparseable/hard-to-grade boxed answers, prompts over 512 tokens, and prompt--solution pairs over 1,024 tokens. Data shuffling enabled with training seed, two data-loader workers, and overlong prompts filtered prior to training. \\
Reward, monitoring, and saving & Binary reward \RecipeCorrectReward{} for a mathematically equivalent last boxed answer and \RecipeWrongReward{} otherwise (no format bonus or reward model). Monitored before training and every 10 steps on an unshuffled 100-problem MATH-500 subset ($n=1$, temperature 0.6, top-$p=0.95$, top-$k$ disabled; monitoring only, never used for selection). Checkpoints saved every 5 steps and evaluated at step \TrainSteps{} (partial controls: \roles{} at step~\RolesStopStep{}, Qwen3-4B at step~\QFourStep{}). \\
\bottomrule
\end{tabular}
\caption{Complete shared training configuration across hardware, optimization, rollout sampling, data filtering, and checkpointing.}
\label{tab:config}
\end{table*}

This section collects the settings needed to reproduce the training runs and evaluations. The experiments themselves are summarized in Appendix~\ref{app:experiments}.

\subsection{Training Recipe and Shared Configuration}
\label{app:complete-training-config}

Table~\ref{tab:training-recipe} compares the three core RLVR algorithms, and Table~\ref{tab:config} specifies all shared optimization, rollout, and data settings. All prompt-matched training runs hold every setting fixed except the rendered prompt string. Under \plain{}, \roles{}, ChatML user, and ChatML system, the exact strings in Appendix~\ref{app:prompts} are passed directly to the tokenizer; ChatML boundary markers map to single special-token IDs \ImStartTokenId{} and \ImEndTokenId{}.

\paragraph{Algorithm differences.} GRPO normalizes advantages by group mean and standard deviation with token-mean loss aggregation. Dr.~GRPO uses the group-centered advantage without standard-deviation scaling and averages the per-sequence token-sum loss divided by the fixed response width \RecipeResponseTokens{}. RLOO subtracts the leave-one-out mean reward of the other seven rollouts and uses token-mean loss aggregation. All three share the clipped policy objective and common hyperparameters in Table~\ref{tab:config}.

\paragraph{Other reported variants.} GRPO+KL enables a low-variance KL penalty (coefficient 0.01) against the frozen base reference policy. The two entropy-regularized runs set the entropy bonus coefficient to 0.003 or 0.01. The NuminaMath runs swap only the training dataset and, for SFT-to-GRPO, initialize from the trained SFT adapter. All other settings remain identical.

\paragraph{Prompt and model differences.} The matched-prompt comparisons alter only the training and monitoring prompt rendering. The Qwen3-1.7B-Base experiments replace only the base weights relative to Qwen2.5-Math-1.5B. The partial Qwen3-4B-Base scale runs additionally use two-way tensor parallelism for rollouts in fp16 and serve only as partial scale checks.

\paragraph{SFT and SFT-to-GRPO.} Supervised fine-tuning (SFT) uses the same rank-\LoRARank{}, $\alpha=\RecipeLoRAAlpha{}$ LoRA adapter on all transformer linear layers with fp16 computation and fp32 adapter weights under two-GPU Distributed Data Parallel with gradient checkpointing. We optimize with AdamW (learning rate $10^{-4}$, $\beta=(0.9,0.999)$, $\epsilon=10^{-8}$, zero weight decay, gradient clip 1.0) and a global batch of 32 sequences (micro-batch 2 per GPU, 8 accumulation steps) for two epochs: 336 steps on 5,401 MATH solutions (after dropping 127 solutions exceeding 1,024 tokens) or 344 steps on all 5,528 NuminaMath solutions. The learning rate warms up linearly for 10 steps and follows a cosine decay to 10\% of peak.

SFT uses the \chat{} prompt with solution targets terminated by EOS ID \EosTokenId{}; prompt tokens are masked so cross-entropy is averaged over solution tokens only. Data are shuffled per epoch and length-grouped, and the final checkpoint is evaluated without validation-based selection. SFT-to-GRPO initializes from this final SFT adapter and continues with the full GRPO recipe above under \chat{}.

For 1.5B and 1.7B training, each T4 GPU hosts one rollout replica (tensor parallelism 1). The partial Qwen3-4B runs and the Oat-Zero-7B evaluation shard the model across both T4 GPUs with tensor parallelism \OatSevenTensorParallel{}.

\subsection{Reward and Grading}

The extractor finds the last \texttt{\textbackslash boxed} or \texttt{\textbackslash fbox} expression, balancing nested braces and accepting unbraced numerals such as \texttt{\textbackslash boxed 5}. Missing or unbalanced boxes yield no extracted answer; an empty \texttt{\textbackslash boxed\{\}} scores \RecipeWrongReward{}. Grading first checks string normalization and otherwise invokes Math-Verify for symbolic equivalence.

The binary reward is \RecipeCorrectReward{} for a mathematically equivalent extracted answer and \RecipeWrongReward{} otherwise, with no separate format reward.

For the four-shot OLMo diagnostic, the targeted free rescore revisits only answers without a readable box using a free-form equivalence checker while preserving strict-grader decisions on all boxed answers; it thus isolates box-formatting losses rather than regrading answer content.

An evaluation answer is counted as ``truncated'' when generation terminates at the maximum response token limit. A correct boxed expression appearing before the token limit can still occur within a truncated answer. Standard scores follow our strict grader, while Appendix~\ref{app:stopping} reports the correct-before-truncation and completed-only diagnostics.

\subsection{Definitions and Paired Uncertainty}

Let $B$ be Base, $R$ the trained model, $P$ its training prompt, and $N$ the shared plain prompt.
\begin{align*}
\text{Base penalty} &= A_B(N)-A_B(P),\\
\text{reported gain} &= A_R(P)-A_B(P),\\
\text{fair gain} &= A_R(N)-A_B(N),\\
\text{repair} &= \text{reported gain}-\text{fair gain},\\
\text{leftover (residual)} &= A_R(P)-A_R(N),\\
\text{half-gain share} &= \frac{\text{Base penalty}}{\text{reported gain}}.
\end{align*}
Therefore, reported gain equals Base penalty plus fair gain plus residual, and repair equals Base penalty plus residual. The main text calls the residual the ``leftover''. ``Reported gain'' here means our standardized gain under the checkpoint's training prompt and our common evaluation protocol.

For a paired interval, one bootstrap draw samples problems with replacement. The same sampled problem indices are used for every model or prompt in the contrast. We use \RecipeBootstrapResamples{} draws, random seed~\RecipeBootstrapSeed{}, and percentile endpoints. The unit is the problem, not the answer or training experiment.

\subsection{Evaluation Protocols and Intervals}

The standard evaluation draws \MainAnswers{} answers for each of \MainProblems{} problems at temperature \MainTemp{}, top-$p$ \MainTopP{}, and a cap of \MainTokens{} new tokens. The entropy evaluation draws \EntropyAnswers{} answers at temperature \EntropyTemp{} with a cap of \EntropyTokens{}. Accuracy intervals resample problems; training-curve intervals resample rollout prompts within steps. Neither interval covers training-seed variation.

\subsection{Software, Compute, and Seeds}

The software stack uses verl \VerlVersion{}, vLLM \VllmVersion{}, Transformers \TransformersVersion{}, PyTorch \TorchVersion{}, and PEFT 0.20.0. Standard training and evaluation use fp16 on Tesla T4 GPUs. The 7B public pair uses vLLM tensor parallelism \OatSevenTensorParallel{} across two T4s; floating-point reductions can rarely change samples.

For evaluation, each problem's seed is the experiment's sampling seed plus its integer identifier. The standard seed is \RecipeSamplingSeed{}; the stated exception is the GRPO seed-1 evaluation, which uses \RecipeSamplingSeedException{}. Training seeds set LoRA initialization, data order, and the rollout sampler. GPU generation is not bit-reproducible.

\subsection{Data and Code Availability}

We plan to release the time-stamped pre-registration document, the code, frozen prompts, configurations, model adapters, data-building and analysis tools, per-sample outputs when available, training logs, metrics, and human-label materials. The release will include manifests with source revisions, row counts, and hashes.

\section{Derailment: Examples, Validation, and the Format Ablation}
\label{app:derail}

\begin{table*}[t]
\centering
\small
\setlength{\tabcolsep}{3.5pt}
\begin{tabular}{lrrrrrr}
\toprule
& \multicolumn{2}{c}{Entropy} & \multicolumn{2}{c}{Accuracy} & \multicolumn{2}{c}{Chat $-$ plain} \\
Base & Plain & Chat & Plain & Chat & Entropy & Accuracy \\
\midrule
Qwen2.5-Math-1.5B & \QTwoFiveMathPlainEnt & \QTwoFiveMathChatEnt & \QTwoFiveMathPlainAcc & \QTwoFiveMathChatAcc & \QTwoFiveMathEnt & \QTwoFiveMathAcc \\
Qwen3-1.7B-Base & \QThreeSmallPlainEnt & \QThreeSmallChatEnt & \QThreeSmallPlainAcc & \QThreeSmallChatAcc & \QThreeSmallEnt & \QThreeSmallAcc \\
Qwen3-4B-Base & \QThreeFourPlainEnt & \QThreeFourChatEnt & \QThreeFourPlainAcc & \QThreeFourChatAcc & \QThreeFourEnt & \QThreeFourAcc \\
Qwen2.5-7B & \QTwoFiveSevenPlainEnt & \QTwoFiveSevenChatEnt & \QTwoFiveSevenPlainAcc & \QTwoFiveSevenChatAcc & \QTwoFiveSevenEnt & \QTwoFiveSevenAcc \\
Qwen2.5-Math-7B & \QTwoFiveMathSevenPlainEnt & \QTwoFiveMathSevenChatEnt & \QTwoFiveMathSevenPlainAcc & \QTwoFiveMathSevenChatAcc & \QTwoFiveMathSevenEnt & \QTwoFiveMathSevenAcc \\
Qwen3-8B-Base & \QThreeEightPlainEnt & \QThreeEightChatEnt & \QThreeEightPlainAcc & \QThreeEightChatAcc & \QThreeEightEnt & \QThreeEightAcc \\
\bottomrule
\end{tabular}
\caption{Absolute plain/chat values and their difference for all \ScaleModels{} math-capable Qwen bases in Figure~\ref{fig:scale}. Entropy and accuracy use the entropy protocol: temperature \EntropyTemp{}, top-$p$ \RecipeRolloutTopP{}, \EntropyTokens{} tokens, and \EntropyAnswers{} answers. Entropy is in nats and accuracy in points; each row uses sampling seed~0.}
\label{tab:scale}
\end{table*}
\begin{figure*}[t]
  \centering
  \includegraphics[width=\textwidth]{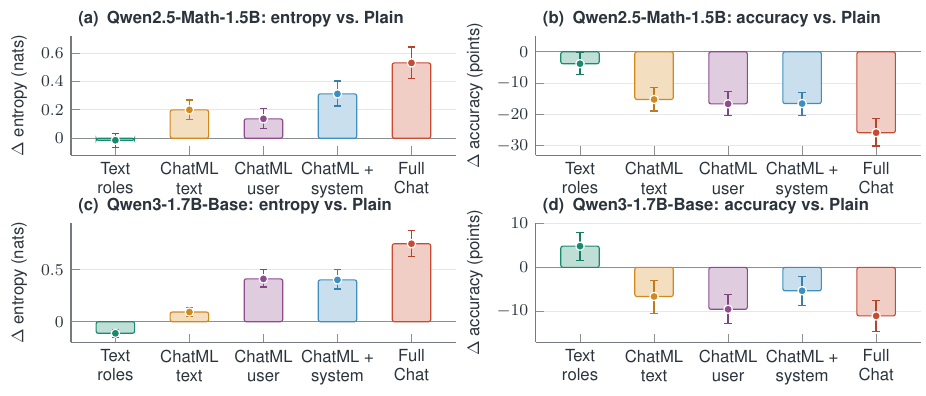}
  \caption{Changes from plain under the entropy protocol: temperature \EntropyTemp{}, top-$p$ \RecipeRolloutTopP{}, \EntropyTokens{} tokens, and \EntropyAnswers{} answers per MATH-500 problem. ChatML markers without a system turn already hurt; full chat also moves the boxed instruction to the system turn. Bars are means and whiskers are \Confidence{} intervals from resampling problems.}
  \label{fig:trigger}
\end{figure*}
\begin{table*}[t]
\centering
\small
\begin{tabular}{llrr}
\toprule
Base & Format & $\Delta$ entropy & $\Delta$ accuracy \\
\midrule
Qwen2.5-Math & text roles & \QTwoRolesEnt & \QTwoRolesAcc \\
& ChatML text & \QTwoTextEnt & \QTwoTextAcc \\
& ChatML user & \QTwoUserEnt & \QTwoUserAcc \\
& ChatML system & \QTwoSysEnt & \QTwoSysAcc \\
& instruction in both & \QTwoBothEnt & \QTwoBothAcc \\
& full chat & \QTwoFiveMathEnt & \QTwoFiveMathAcc \\
\midrule
Qwen3 & text roles & \QThreeRolesEnt & \QThreeRolesAcc \\
& ChatML text & \QThreeTextEnt & \QThreeTextAcc \\
& ChatML user & \QThreeUserEnt & \QThreeUserAcc \\
& ChatML system & \QThreeSysEnt & \QThreeSysAcc \\
& instruction in both & \QThreeBothEnt & \QThreeBothAcc \\
& full chat & \QThreeSmallEnt & \QThreeSmallAcc \\
\bottomrule
\end{tabular}
\caption{Format trigger under the entropy protocol (temperature \EntropyTemp{}, top-$p$ \RecipeRolloutTopP{}, \EntropyTokens{} tokens, \EntropyAnswers{} answers): change from plain as estimate [\Confidence{} interval]. Entropy is in nats; accuracy is in points. Every format for a model uses its standard EOS tokens.}
\label{tab:trigger}
\end{table*}

This section supports Section~\ref{sec:derail}. It first shows what a derailed answer looks like, then reports the absolute values behind Figure~\ref{fig:scale}, the human validation of the detector, and the format ablation that locates the trigger.

\subsection{A Same-Problem Example}

Figure~\ref{fig:same-problem} shows two answer excerpts from the same MATH-500 problem (example~\QualUid{}) and sample index under \chat{} and \plain{}. The bracketed ``Hallucinated problem'' tags are editorial annotations, and the bracketed ellipsis marks omitted middle text.

\begin{figure*}[tb]
\begin{minipage}[t]{0.48\textwidth}
\noindent\textbf{Chat: off topic.}\par
\begin{lstlisting}
[Hallucinated problem:] Find the area of the region bounded by the polar curve $r = 3 \sin \theta.$  Enter your answer in the form $\frac{a \pi}{b},$ where $a$ and $b$ are positive coprime integers. signup
 signup
[Hallucinated problem:] Convert the point $(3,4)$ in rectangular coordinates to polar coordinates.  Enter your answer in the form $(r,\theta),$ where $r > 0$ and $0 \le \theta < 2 \pi.$ signup
 signup
[Hallucinated problem:] Find the area of the region enclosed by the polar curve $r = 1 + \sin \theta.$ signup
 signup
[…]
\end{lstlisting}
\end{minipage}\hfill
\begin{minipage}[t]{0.48\textwidth}
\noindent\textbf{Plain: on task.}\par
\begin{lstlisting}
 To convert the point \((0, 3)\) from rectangular coordinates to polar coordinates, we need to find the radius \(r\) and the angle \(\theta\).

The formulas to convert from rectangular coordinates \((x, y)\) to polar coordinates \((r, \theta)\) are:

1. \( r = \sqrt{x^2 + y^2} \)
2. \( \theta = \arctan\left(\frac{y}{x}\right) \)

[…]
Thus, the polar coordinates are:
\[
\boxed{(3, \frac{\pi}{2})}
\]
\end{lstlisting}
\end{minipage}
\caption{Answers of untrained Qwen2.5-Math-1.5B to the same MATH-500 problem. Left: with \chat{}, it invents new problems. Right: with \plain{}, it solves the given one.}
\label{fig:same-problem}
\end{figure*}

\subsection{Base-Model Scale Measurements}

Table~\ref{tab:scale} lists the absolute values and differences behind the base-model scale comparison.

\subsection{Human Validation of the Detector}

The blinded validation used \HumanWindowCount{} windows: \HumanWindowsPerKind{} detector-derailed and \HumanWindowsPerKind{} matched clean windows for each of \HumanBaseCount{} small Qwen bases. For each base, the clean answers were sampled separately; their start positions were drawn from that base's derailed onset positions and clipped so the \HumanWindowTokens-token excerpt fit. Selection and shuffling used seed~0. Each blinded annotation item showed the problem and excerpt without revealing the detector flag. \HumanRaterCountCap{} study-team raters independently used T for on task, D for degraded or off task, and U for unclear. On the main bases before adjudication, rater~1 marked \HumanFirstRaterOneMainFlagged{} flagged and \HumanFirstRaterOneMainClean{} clean windows D; rater~2 marked \HumanFirstRaterTwoMainFlagged{} and \HumanFirstRaterTwoMainClean{}, with \HumanFirstRaterTwoMainUnclear{} flagged windows unclear. Their first-round agreement, \HumanFirstAgree{} with $\kappa=\HumanFirstKappa{}$, is the main reliability result. Table~\ref{tab:human-validation} gives the final labels.

The first guide did not specify how to label a short junk burst followed by sensible work. For the final validation labels, we therefore defined D as any junk burst, even if the text later returns to the problem. Each rater separately re-labelled the \HumanDisagreementCount{} disagreements after seeing both earlier labels, still blinded to the detector flag. They agreed on \HumanAdjudAgreeCount{} ($\kappa=\HumanAdjudKappa{}$), and \HumanUnresolvedCount{} windows stayed unresolved. Seeing the earlier labels and using the sharper rule makes adjudication less independent than the first round, and the rule resembles what the entropy detector flags.

An auxiliary blinded LLM-as-judge check on the same windows (using two independent blinded LLM raters, one seeing text only and one seeing both problem and text) scored all 40 flagged windows on the two main bases, marking \BlindDerailedCount{} as degraded (agreement \RaterAgreeCount{} on scorable windows). Our human adjudication remains the primary validation (\HumanMainFlaggedD{} of 38 resolved windows marked D). Many human-D flagged windows contain only a short junk burst before the text recovers; the label does not imply that the entire answer remains off task.

\begin{table}[tb]
\centering
\small
\begin{tabular}{lrr}
\toprule
Base & Flagged & Clean \\
\midrule
Qwen2.5-Math-1.5B & \HumanQTwoFlaggedD & \HumanQTwoCleanD \\
Qwen3-1.7B-Base & \HumanQThreeFlaggedD & \HumanQThreeCleanD \\
Main bases & \HumanMainFlaggedD & \HumanMainCleanD \\
Qwen2.5-1.5B & \HumanGeneralFlaggedD & \HumanGeneralCleanD \\
All bases & \HumanAllFlaggedD & \HumanAllCleanD \\
\bottomrule
\end{tabular}
\caption{Final human D labels among resolved T/D windows. ``Flagged'' means detector-derailed. The general Qwen2.5-1.5B row shows that the detector misses much broken text on that base.}
\label{tab:human-validation}
\end{table}

\subsection{The Format Ablation}

The format ablation locates the trigger (Figure~\ref{fig:trigger} and Table~\ref{tab:trigger}). ChatML markers already raise entropy and lower accuracy without a system turn. A new prompt separates the two changes between ChatML system and full chat by keeping the instruction in both turns. Removing the user-turn instruction raises entropy by \QTwoMissingUserEntropy{} on Qwen2.5-Math and \QThreeMissingUserEntropy{} on Qwen3. Adding that instruction to the system text adds no detected entropy: \QTwoSystemInstructionEntropy{} and \QThreeSystemInstructionEntropy{}. Accuracy acts differently. On Qwen2.5-Math, the system copy costs \QTwoSystemInstructionAccuracy{} points, while removing the user copy changes accuracy by \QTwoMissingUserAccuracy{} points. Thus the two prompt changes affect different measures.

In this zero-shot entropy-protocol setup, the \NonQwenControlsLower{} non-Qwen format-ablation controls (Appendix~\ref{app:prompts}) are already off topic under plain, so they are not clean controls. The expanded standard-protocol zero-shot and matched four-shot screens in Appendix~\ref{app:crossfamily} give a broader cross-family scope check. For a Qwen base, a plain prompt or plain-text roles is safer unless training and evaluation require ChatML.

\section{Entropy Analyses}
\label{app:entropy}

This section supports Section~\ref{sec:matched}. It gives the details of the censoring analysis, the roles-trained control, and an exploratory reward-versus-entropy fit.

\paragraph{Censoring analysis.} The derailment point is the first \DerailWindow-token window whose mean entropy is above \DerailThreshold{} nats. The cut discards that window and the whole suffix rather than masking only high-entropy windows. It removes \ChatEntropySuffixShareRange{} of the chat drop, but the meaningful result is the retained-share contrast: \ChatCutPercentRange{} for chat versus \PlainCutPercentRange{} for plain. Retained prefixes differ in length and position, and an answer can recover. Masked-window, position-matched, and detector-by-truncation controls require per-token rollout trajectories that were not retained during evaluation, so they are not reported here. Sweeping across our preregistered detector threshold grid gives \DetectorChatPercentRange{} retained for chat versus \DetectorPlainPercentRange{} for plain. The detector also misses low-entropy junk: on general Qwen2.5-1.5B, humans marked \HumanGeneralCleanD{} detector-clean resolved windows D.

\paragraph{Roles-trained control.} The roles adapter stopped at step \RolesStopStep{} of \TrainSteps{}. As registered, we then checked the locked entropy line without refitting it. We define excess drop as the arm's entropy drop minus plain's, so positive means a larger drop than plain. Roles has \RolesOwnXDrop{}, versus the locked prediction \RolesLockedXDrop{} (observed minus predicted \RolesLockMiss{}). Adding it leaves the rank correlation across all \PromptArmCount{} arms at \RolesFiveArmRho{}.

\paragraph{Reward-versus-entropy fit.} In an exploratory reward-versus-entropy fit, early chat steps predict final reward badly; plain fits lack the same consistent miss. Some slope intervals overlap, so this result does not refute a universal entropy law. A single curve can mix off-topic repair with on-topic learning.

\section{Stopping and Prompt Fidelity}
\label{app:stopping}

\begin{table*}[t]
\centering
\small
\setlength{\tabcolsep}{3pt}
\begin{tabular}{lrrr}
\toprule
Comparison & Standard & Correct before truncation & Completed only \\
\midrule
Qwen2.5-Math Base chat penalty & \StopQTwoPenaltyStandard & \StopQTwoPenaltyLenient & \StopQTwoPenaltyCompleted \\
Oat-Zero chat repair & \StopOatRepairStandard & \StopOatRepairLenient & \StopOatRepairCompleted \\
Qwen3 Base chat penalty & \StopQThreePenaltyStandard & \StopQThreePenaltyLenient & \StopQThreePenaltyCompleted \\
Qwen3 GRPO chat repair & \StopQThreeGrpoStandard & \StopQThreeGrpoLenient & \StopQThreeGrpoCompleted \\
Qwen3 Dr. GRPO chat repair & \StopQThreeDrStandard & \StopQThreeDrLenient & \StopQThreeDrCompleted \\
Qwen3 RLOO chat repair & \StopQThreeRlooStandard & \StopQThreeRlooLenient & \StopQThreeRlooCompleted \\
\midrule
\multicolumn{4}{l}{Standard scoring across output caps} \\
Comparison & \MainTokens{} & \LongCapTokens{} & Paired change \\
\midrule
Qwen2.5-Math Base chat penalty & \StopQTwoPenaltyStandard & \LongQTwoPenaltyStandard & \LongQTwoPenaltyChange \\
Qwen3 Base chat penalty & \StopQThreePenaltyStandard & \LongQThreePenaltyStandard & \LongQThreePenaltyChange \\
Qwen3 GRPO chat repair & \StopQThreeGrpoStandard & \LongQThreeGrpoStandard & \LongQThreeGrpoChange \\
\bottomrule
\end{tabular}
\caption{Stopping controls in accuracy points with \Confidence{} intervals from paired problem resampling. The first panel changes the scoring rule at the \MainTokens-token cap. The second compares standard scoring across caps; change is \LongCapTokens{} minus \MainTokens{}. A penalty is Base plain minus Base chat. A repair is the trained model's reduction in that penalty. The roles-trained repair contrast and Oat-Zero roles cells are outside this analysis.}
\label{tab:stopping}
\end{table*}

A large share of the Qwen2.5-Math chat penalty comes from answers that reach the length cap. This section asks whether that share is an artefact of the scoring rule, the cap, or a missing stop token.

Table~\ref{tab:stopping} compares three stopping controls for each Base penalty and learned repair.

The public-checkpoint evaluation reconstructs the training prompt, then evaluates the checkpoint and Base under that prompt and under plain. Standard evaluation does not stop at the ChatML end-of-turn token. A new accuracy rerun that stops there changes the Qwen2.5-Math penalty by \ImEndPenaltyChange{} and Oat-Zero repair by \ImEndRepairChange{}. In same-seed answers, end-of-turn is followed by more text in only \ImEndBaseContinued{} Base answers and \ImEndOatContinued{} Oat-Zero answers; no final box changes. The missing end-of-turn stop therefore does not explain the accuracy result. The entropy/derailment rerun remains unavailable.

The stopping denominators are explicit in Table~\ref{tab:stopping-denoms}. A cell is retained when at least one of its \MainAnswers{} answers finishes before the cap. A completed-only contrast keeps a problem only when every required cell is retained.

\begin{table}[tb]
\centering
\small
\begin{tabular}{llrr}
\toprule
Base & Cell & Truncated & Retained \\
\midrule
Qwen2.5-Math & Base plain & \StopQTwoBasePlainTrunc & \StopQTwoBasePlainRetained \\
& Base chat & \StopQTwoChatTrunc & \StopQTwoBaseChatCompletedProblems \\
& Oat-Zero plain & \StopOatPlainTrunc & \StopOatPlainRetained \\
& Oat-Zero chat & \StopOatChatTrunc & \StopOatChatRetained \\
\midrule
Qwen3 & Base plain & \StopQThreeBasePlainTrunc & \StopQThreeBasePlainRetained \\
& Base chat & \StopQThreeBaseChatTrunc & \StopQThreeBaseChatRetained \\
& GRPO plain & \StopQThreeGrpoPlainTrunc & \StopQThreeGrpoPlainRetained \\
& GRPO chat & \StopQThreeGrpoChatTrunc & \StopQThreeGrpoChatRetained \\
\bottomrule
\end{tabular}
\caption{Per-cell truncation and retained-problem denominators at the \MainTokens-token cap. Retained means at least one completed answer among \MainAnswers{}.}
\label{tab:stopping-denoms}
\end{table}

The CPU stopping controls compare standard, correct-before-truncation, and completed-only scores. Standard scoring uses the last mathematically equivalent balanced box, even in a capped answer. Correct-before-truncation also accepts any earlier equivalent balanced box in a capped answer; it does not add the grader's other box forms. Completed-only scoring averages only answers that ended before the cap. The Oat-Zero repair contrast retains $n=\StopOatRepairCompletedN{}$ problems and the Qwen3 GRPO repair contrast $n=\StopQThreeRepairCompletedN{}$. This conditional diagnostic is not an estimate of what capped answers would have done with more tokens.

The lenient score changes the Qwen2.5-Math result little. The completed-only result is much smaller. Thus most of the Qwen2.5-Math chat penalty is associated with answers that hit the cap. This is an association, not a causal result. The Qwen3 changes are smaller, and all three completed-only repair intervals include zero.

The preregistered longer-cap prediction was written before the runs. It predicted that the Qwen2.5-Math chat penalty would stay near \StopQTwoPenaltyStandard{} if more room did not recover most capped chat answers. Under the same MATH-500 sampling protocol, the penalty was \LongQTwoPenaltyStandard{} at \LongCapTokens{} tokens. Its paired change from the \MainTokens-token cap was \LongQTwoPenaltyChange{}. The interval includes zero, so we do not treat the point change as an increase. Of the chat answers that hit the shorter cap, \LongQTwoChatStillTruncated{} still hit the longer cap. Thus, on Qwen2.5-Math-1.5B/MATH-500, the penalty is not an artefact of the \MainTokens- rather than \LongCapTokens-token cap; most cap-hitting chat answers still did not finish with \LongCapExtraRoom{} more room.

Qwen3 gives the same broad control result. Its Base chat penalty was \StopQThreePenaltyStandard{} at \MainTokens{} tokens and \LongQThreePenaltyStandard{} at \LongCapTokens{} tokens. Chat repair was \StopQThreeGrpoStandard{} and \LongQThreeGrpoStandard{}, with paired change \LongQThreeGrpoChange{}. Qwen2.5-Math has a \QTwoContextTokens-token context that includes the prompt. We therefore did not use a \QTwoContextTokens-new-token cap, which would not fit without a long-context override. The \LongCapTokens-token cap stays within that context and keeps the two model families comparable.

These longer-cap results use one sampling seed, the same chat and plain prompts, and the same sampling protocol at both caps. They do not show that derailment causes the penalty. They also do not show that an answer can never finish with more room. The result is limited to these models, prompts, MATH-500 protocol, and two tested caps.

\section{Complete Accounting}
\label{app:accounting}

\begin{table*}[p]
\centering
\small
\setlength{\tabcolsep}{3.5pt}
\begin{tabular}{@{}lrrrrr@{}}
\toprule
Model / seed & Reported & Base penalty & Fair gain & Repair & Residual \\
\midrule
\multicolumn{6}{@{}l}{\textit{Qwen2.5-Math-1.5B}} \\
GRPO, seed~0 & \stk{\AOneReported} & \stk{\QTwoBasePenCI} & \stk{\AOneFair} & \stk{\AOneRepair} & \stk{\AOneResidual} \\
GRPO, seed~1 & \stk{\ATwoReported} & \stk{\QTwoBasePenCI} & \stk{\ATwoFair} & \stk{\ATwoRepair} & \stk{\ATwoResidual} \\
Dr. GRPO & \stk{\AThreeReported} & \stk{\QTwoBasePenCI} & \stk{\AThreeFair} & \stk{\AThreeRepair} & \stk{\AThreeResidual} \\
RLOO & \stk{\AFourReported} & \stk{\QTwoBasePenCI} & \stk{\AFourFair} & \stk{\AFourRepair} & \stk{\AFourResidual} \\
GRPO + KL & \stk{\AFiveReported} & \stk{\QTwoBasePenCI} & \stk{\AFiveFair} & \stk{\AFiveRepair} & \stk{\AFiveResidual} \\
GRPO + entropy \EntropyBonusSmall & \stk{\ASixReported} & \stk{\QTwoBasePenCI} & \stk{\ASixFair} & \stk{\ASixRepair} & \stk{\ASixResidual} \\
GRPO + entropy \EntropyBonusLarge & \stk{\ASevenReported} & \stk{\QTwoBasePenCI} & \stk{\ASevenFair} & \stk{\ASevenRepair} & \stk{\ASevenResidual} \\
GRPO, NuminaMath & \stk{\AEightReported} & \stk{\QTwoBasePenCI} & \stk{\AEightFair} & \stk{\AEightRepair} & \stk{\AEightResidual} \\
\midrule
\multicolumn{6}{@{}l}{\textit{Qwen3-1.7B-Base}} \\
GRPO & \stk{\QNineGReported} & \stk{\QThreeBasePenCI} & \stk{\QNineGFair} & \stk{\QNineGRepair} & \stk{\QNineGResidual} \\
Dr. GRPO & \stk{\QNineDReported} & \stk{\QThreeBasePenCI} & \stk{\QNineDFair} & \stk{\QNineDRepair} & \stk{\QNineDResidual} \\
RLOO & \stk{\QNineRReported} & \stk{\QThreeBasePenCI} & \stk{\QNineRFair} & \stk{\QNineRRepair} & \stk{\QNineRResidual} \\
\midrule
\multicolumn{6}{@{}l}{\textit{Qwen2.5-Math-1.5B}} \\
Oat-Zero-1.5B (public) & \stk{\OatReported} & \stk{\QTwoBasePenCI} & \stk{\OatFair} & \stk{\OatRepair} & \stk{\OatResidual} \\
$\pi_1$ under the $\pi_1$ training prompt (public) & \stk{\PiRegistered} & \stk{\PiPenalty} & \stk{\PiFair} & \stk{\PiRepair} & \stk{\PiResidual} \\
Reinforce-Ada (public) & \stk{\AdaReported} & \stk{\AdaPenalty} & \stk{\AdaFair} & \stk{\AdaRepair} & \stk{\AdaResidual} \\
\midrule
\multicolumn{6}{@{}l}{\textit{Qwen2.5-Math-7B}} \\
Oat-Zero-7B (public) & \stk{\OatSevenReported} & \stk{\OatSevenPenalty} & \stk{\OatSevenFair} & \stk{\OatSevenRepair} & \stk{\OatSevenResidual} \\
SimpleRL-Zoo-7B (public; inferred prompt) & \stk{\SimpleRlReported} & \stk{\SimpleRlPenalty} & \stk{\SimpleRlFair} & \stk{\SimpleRlRepair} & \stk{\SimpleRlResidual} \\
\midrule
\multicolumn{6}{@{}l}{\textit{Qwen3-4B-Base}} \\
seed~0 (step-\QFourStep{} partial) & \stk{\QFourSZeroReported} & \stk{\QFourBasePenCI} & \stk{\QFourSZeroFair} & \stk{\QFourSZeroRepair} & \stk{\QFourSZeroResidual} \\
seed~1 (step-\QFourStep{} partial) & \stk{\QFourSOneReported} & \stk{\QFourBasePenCI} & \stk{\QFourSOneFair} & \stk{\QFourSOneRepair} & \stk{\QFourSOneResidual} \\
\bottomrule
\end{tabular}\par\vspace{5pt}
The 7B row uses MATH-500 avg@\MainAnswers{} with fp16, vLLM tensor parallelism over \OatSevenTensorParallel{} GPUs, temperature \MainTemp{}, top-$p$ \MainTopP{}, and a \MainTokens-token cap. Base scores are \OatSevenBaseChat{}, \OatSevenBasePlain{}, and \OatSevenBaseRoles{} under chat, plain, and roles. Oat-Zero-7B scores \OatSevenChat{}, \OatSevenPlain{}, and \OatSevenRoles{}. The roles gain is \OatSevenRolesGain{} points. Base chat truncates \OatSevenBaseChatTrunc{} of answers; GSM8K was not evaluated at 7B.
\caption{All MATH-500 training-prompt accounting rows under the standard protocol. Each cell is an estimate with a \Confidence{} interval from resampling problems, in accuracy points. Rows that share a Base are dependent. The \QFourAccountingRows{} Qwen3-4B GRPO rows are partial step-\QFourStep{} scale checks and enter no rule.}
\label{tab:accounting}
\end{table*}
\begin{table*}[tb]
\centering
\small
\setlength{\tabcolsep}{2.5pt}
\begin{tabular}{@{}llrrr@{}}
\toprule
Set / Base & Model & Base penalty & Fair gain & Repair \\
\midrule
GSM8K / Qwen2.5 & eight RL-from-Base rows & \GsmQTwoPenalty & \GsmQTwoFairRange & \GsmQTwoRepairRange \\
GSM8K / Qwen3 & GRPO & \GsmQThreePenalty & \GsmQThreeGrpoFair & \GsmQThreeGrpoRepair \\
& Dr. GRPO & \GsmQThreePenalty & \GsmQThreeDrFair & \GsmQThreeDrRepair \\
& RLOO & \GsmQThreePenalty & \GsmQThreeRlooFair & \GsmQThreeRlooRepair \\
\midrule
MATH-500 / Qwen2.5 & SFT(MATH)$\to$GRPO & \QTwoBasePenCI & \SftMathFair & \SftMathRepair \\
& SFT(Numina)$\to$GRPO, seed~0 & \QTwoBasePenCI & \SftNuminaZeroFair & \SftNuminaZeroRepair \\
& SFT(Numina)$\to$GRPO, seed~1 & \QTwoBasePenCI & \SftNuminaOneFair & \SftNuminaOneRepair \\
GSM8K / Qwen2.5 & SFT(MATH)$\to$GRPO & \GsmQTwoPenalty & \SftGsmMathFair & \SftGsmMathRepair \\
& SFT(Numina)$\to$GRPO, seed~0 & \GsmQTwoPenalty & \SftGsmNuminaZeroFair & \SftGsmNuminaZeroRepair \\
& SFT(Numina)$\to$GRPO, seed~1 & \GsmQTwoPenalty & \SftGsmNuminaOneFair & \SftGsmNuminaOneRepair \\
\bottomrule
\end{tabular}
\caption{Compact accounting in accuracy points under the standard protocol. Brackets are paired \Confidence{} intervals; ranges summarize rows. SFT-to-GRPO MATH-500 rows are included because they resolve a reported variant.}
\label{tab:gsm-accounting}
\end{table*}
\begin{table*}[tb]
\centering
\small
\setlength{\tabcolsep}{2.5pt}
\begin{tabular}{lrrrr}
\toprule
& \multicolumn{2}{c}{MATH-500, $k=\PassBudget$} & \multicolumn{2}{c}{OlympiadBench, $k=\OlympiadBudget$} \\
Model & avg@$k$ & pass@$k$ & avg@$k$ & pass@$k$ \\
\midrule
Qwen3 Base & \QThreeBaseMathCell & \QThreeBaseMathPassCell & \QThreeBaseOlyCell & \QThreeBaseOlyPassCell \\
Qwen3 chat-trained GRPO & \QThreeGrpoMathCell & \QThreeGrpoMathPassCell & \QThreeGrpoOlyCell & \QThreeGrpoOlyPassCell \\
Qwen3 plain-trained GRPO & \QThreePlainMathCell & \QThreePlainMathPassCell & \multicolumn{2}{c}{---} \\
Dr. GRPO & 64.80 & 93.60 & 28.40 & 63.00 \\
RLOO & 64.10 & 92.60 & 27.80 & 62.60 \\
SFT on MATH & 34.40 & 87.60 & 9.60 & 51.00 \\
SFT on NuminaMath & 56.60 & 94.40 & 23.90 & 61.10 \\
\midrule
Qwen2.5 GRPO & \QTwoGrpoMathCell & \QTwoGrpoMathPassCell & \QTwoGrpoOlyCell & \QTwoGrpoOlyPassCell \\
Qwen2.5 Dr. GRPO & \QTwoDrMathCell & \QTwoDrMathPassCell & \QTwoDrOlyCell & \QTwoDrOlyPassCell \\
Qwen2.5 RLOO & \QTwoRlooMathCell & \QTwoRlooMathPassCell & 30.90 & 63.30 \\
\bottomrule
\end{tabular}
\caption{Completed evaluations under the plain prompt at temperature \MainTemp{}, top-$p$ \MainTopP{}, and a \MainTokens-token cap. MATH-500 has \MainProblems{} problems and \PassBudget{} answers per problem; OlympiadBench has \OlympiadProblems{} and \OlympiadBudget{}. Brackets give 95\% problem-bootstrap intervals (2,000 resamples, seed~0); the dash indicates the single unrun OlympiadBench cell (plain-trained Qwen3 GRPO).}
\label{tab:qwen3-completion}
\end{table*}

This section gives every value behind Figure~\ref{fig:accounting}, the same accounting on GSM8K and for SFT-to-GRPO runs, the $\pi_1$ protocol check, and the completion evaluations under the shared prompt.

\subsection{All MATH-500 Accounting Rows}

Table~\ref{tab:accounting} gives every MATH-500 accounting row used in the paper.

\subsection{GSM8K and SFT-to-GRPO Accounting}

The Qwen2.5 ranges below cover the same eight RL-from-Base rows as Table~\ref{tab:accounting}. For SFT-to-GRPO, reported gain includes the SFT stage because Base is the untrained model; SFT(MATH)$\to$GRPO reports \SftMathReported{} on MATH-500 even though its fair gain is negative.

\subsection{Public-Checkpoint Protocol Check}

Table~\ref{tab:pi1} shows how the prompt and protocol change the $\pi_1$ conclusion.

\begin{table}[tb]
\centering
\small
\setlength{\tabcolsep}{3pt}
\begin{tabular}{@{}>{\raggedright\arraybackslash}p{0.42\columnwidth}rrr@{}}
\toprule
Prompt / protocol & $\pi_1$ & Base & Gain \\
\midrule
Registered $\pi_1$ training prompt, standard & \PiOsrScore & \PiOsrBaseScore & \stk{\PiRegistered} \\
\chat, standard & \PiChatScore & \PiChatBaseScore & \stk{\PiChatGain} \\
Authors' chat, greedy / \LongCapTokens{} & \PiAuthorsScore & \PiAuthorsBaseScore & \stk{\PiAuthorsGain} \\
Shared plain, standard & \PiPlainScore & \PiPlainBaseScore & \stk{\PiFair} \\
\bottomrule
\end{tabular}\par\vspace{5pt}
Adding the authors' stop IDs to the registered $\pi_1$ training prompt row changes $\pi_1$/Base to \PiOsrStopScore{}/\PiOsrStopBaseScore{} and the gain to \PiOsrStopGain{}. The main text and accounting table use the no-stop standard row so stopping matches the other vLLM evaluations.
\caption{The $\pi_1$ protocol comparison. The first, second, and fourth rows use the standard protocol without added ChatML stop IDs; the authors' row uses greedy decoding, a \LongCapTokens-token cap, and their stop IDs.}
\label{tab:pi1}
\end{table}

\subsection{Completion Evaluations}

Table~\ref{tab:qwen3-completion} reports the completion evaluations under the plain prompt. Here avg@$k$ is the percentage of all sampled answers that are correct, and pass@$k$ is the percentage of problems with at least one correct answer.

A post hoc paired analysis takes the arithmetic mean of the GRPO, Dr.~GRPO, and RLOO within-base gains, then resamples matched problems. Under the shared plain prompt, the Qwen3 minus Qwen2.5-Math gain is \CrossMathPassOneDiff{} points on MATH-500 pass@1 and \CrossOlyPassOneDiff{} on OlympiadBench pass@1; the high-$k$ differences are unresolved at \CrossMathPassHighDiff{} for pass@64 and \CrossOlyPassHighDiff{} for pass@32.

\subsection{Competition-Benchmark Scope}
\label{app:competition}

The Oat-Zero-1.5B evaluation uses avg@\OlympiadBudget{} on three small competition sets (Table~\ref{tab:competition}). AIME 2025 postdates Qwen2.5-Math's release. AIME 2024 and AMC 2023 are only less likely to overlap training; we do not call them contamination-free.

\begin{table}[tb]
\centering
\small
\begin{tabular}{lrrr}
\toprule
Set ($n$) & Base penalty & Fair gain & Share \\
\midrule
AIME 2024 (\AimeTwentyFourProblems) & \stk{\AimeTwentyFourPenalty} & \stk{\AimeTwentyFourFair} & \AimeTwentyFourShare \\
AIME 2025 (\AimeTwentyFiveProblems) & \stk{\AimeTwentyFivePenalty} & \stk{\AimeTwentyFiveFair} & \AimeTwentyFiveShare \\
AMC 2023 (\AmcTwentyThreeProblems) & \stk{\AmcTwentyThreePenalty} & \stk{\AmcTwentyThreeFair} & \AmcTwentyThreeShare \\
Pooled (\CompetitionProblems) & \stk{\CompetitionPooledPenalty} & \stk{\CompetitionPooledFair} & \CompetitionPooledShare \\
\bottomrule
\end{tabular}
\caption{Prompt accounting outside MATH-500. Penalty and fair gain are accuracy points with paired \Confidence{} intervals. Share is penalty divided by reported gain.}
\label{tab:competition}
\end{table}

The near-zero AIME penalties contrast with the larger AMC penalty. The larger AMC penalty is consistent with the headroom account, but benchmark differences prevent a causal or monotonic conclusion. The pooled accounting is reported gain \CompetitionPooledReported{}, fair gain \CompetitionPooledFair{}, repair \CompetitionPooledRepair{}, and residual \CompetitionPooledResidual{}.

\section{Cross-Family Screens}
\label{app:crossfamily}

\begin{table*}[tb]
\centering
\small
\setlength{\tabcolsep}{2.5pt}
\begin{tabular}{@{}p{2.55cm}p{3.25cm}rrrp{3.05cm}p{2.25cm}@{}}
\toprule
Model & Chat tokenizer source & $A$(plain) & $A$(own chat) & $A$(own chat, user turn) & Penalty [\Confidence{} CI] & Status \\
\midrule
Qwen2.5-Math-1.5B & Qwen2.5-Math-1.5B (self) & \CrossQTwoPlain & \CrossQTwoChat & \CrossQTwoUser & \CrossQTwoPenaltyCI & reference \\
Qwen3-1.7B-Base & Qwen3-1.7B-Base (self) & \CrossQThreePlain & \CrossQThreeChat & \CrossQThreeUser & \CrossQThreePenaltyCI & reference \\
\midrule
DeepSeek-Math-7B-Base & DeepSeek-Math-7B-Instruct & \CrossDeepSeekPlain & -- & -- & -- & below threshold \\
Llama-3.1-8B & Llama-3.1-8B-Instruct & \CrossLlamaPlain & \CrossLlamaChat & \CrossLlamaUser & \CrossLlamaPenaltyCI & below threshold \\
OLMo-2-1124-7B & OLMo-2-1124-7B-Instruct & \CrossOlmoSevenPlain & \CrossOlmoSevenChat & \CrossOlmoSevenUser & \CrossOlmoSevenPenaltyCI & below threshold \\
Mistral-7B-v0.3 & Mistral-7B-Instruct-v0.3 & \CrossMistralPlain & \CrossMistralChat & \CrossMistralUser & \CrossMistralPenaltyCI & below threshold \\
OLMo-2-0425-1B & OLMo-2-0425-1B-Instruct & \CrossOlmoOnePlain & \CrossOlmoOneChat & \CrossOlmoOneUser & \CrossOlmoOnePenaltyCI & below threshold \\
SmolLM3-3B-Base & SmolLM3-3B-Base (self) & \CrossSmolPlain & \CrossSmolChat & \CrossSmolUser & \CrossSmolPenaltyCI & below threshold; reverse \\
Gemma-3-1B-Base & Gemma-3-1B-Instruct & -- & -- & -- & -- & unsupported (fp16) \\
\bottomrule
\end{tabular}
\caption{Predeclared zero-shot cross-family screen on MATH-500. $A$ is problem-averaged avg@\MainAnswers{} in points. Each base uses the shared plain prompt and its own family's chat tokenizer. Penalty is $A(\text{plain})-A(\text{own chat})$ with a paired problem-bootstrap \Confidence{} interval. The Qwen rows serve as reference checks using the standard plain-prompt evaluations. Every completed non-Qwen plain score fell below the \CrossEligibility-point eligibility threshold.}
\label{tab:cross-family}
\end{table*}
\begin{table*}[tb]
\centering
\small
\begin{tabular}{lrl}
\toprule
Base & Four-shot penalty & Reading \\
\midrule
DeepSeek-Math-7B-Base & \FourShotDeepSeekPenalty & eligible; no damage/help \\
OLMo-2-1124-7B & \FourShotOlmoPenalty & eligible; strict-grader damage \\
Llama-3.1-8B & \FourShotLlamaPenalty & eligible; no damage/help \\
SmolLM3-3B-Base & \FourShotSmolPenalty & eligible; no damage/help \\
Mistral-7B-v0.3 & -- & below eligibility threshold \\
OLMo-2-0425-1B & -- & below eligibility threshold \\
\midrule
Qwen2.5-Math-1.5B & \FourShotQTwoPenalty & reference, not in Holm family \\
Qwen3-1.7B-Base & \FourShotQThreePenalty & reference, not in Holm family \\
\bottomrule
\end{tabular}
\medskip

\begin{tabular}{lrrr}
\toprule
OLMo arm & Strict score & Targeted free rescore & Readable box \\
\midrule
Plain four-shot & \FourShotOlmoStrictPlain & \FourShotOlmoFreePlain & \FourShotOlmoPlainBoxRate \\
Own-chat four-shot & \FourShotOlmoStrictChat & \FourShotOlmoFreeChat & \FourShotOlmoChatBoxRate \\
\bottomrule
\end{tabular}
\caption{Predeclared matched four-shot cross-family screen on MATH-500. Penalty is plain four-shot accuracy minus own-chat four-shot accuracy, in points with paired \Confidence{} intervals. Eligibility requires plain accuracy of at least \CrossEligibility{} points. Holm--Bonferroni correction controls the family-wise error rate over the four eligible non-Qwen bases. The lower panel gives the OLMo diagnostic.}
\label{tab:cross-family-fourshot}
\end{table*}

We specified the eligibility criteria before running any evaluation: a non-Qwen base entered the primary test only if its plain-prompt MATH-500 avg@\MainAnswers{} reached at least \CrossEligibility{} points. Re-evaluating the Qwen reference models under this evaluation setup reproduced their own-chat avg@\MainAnswers{} within \CrossQTwoGateDiffCI{} for Qwen2.5-Math-1.5B and \CrossQThreeGateDiffCI{} for Qwen3-1.7B-Base (\Confidence{} intervals).

The zero-shot primary test had no eligible non-Qwen members and is therefore inconclusive. DeepSeek-Math-7B-Base reached our \CrossSessionHours-hour compute-window limit before completing its chat evaluations; we did not rerun them because its plain score (\CrossDeepSeekPlain{}) was already below the eligibility threshold. The Qwen3 penalty in Table~\ref{tab:cross-family} (\CrossQThreePenaltyCI{}, versus \QThreeBasePenCI{} in Table~\ref{tab:accounting}) reflects an independent sampling draw.

The matched four-shot screen gives every model the same \FourShotExampleCount{} solved examples, formatted either as plain text or as user and assistant turns in each family's own chat template. Thus ``own chat'' encompasses the full family template, including any default boilerplate it inserts.

Only OLMo-2-1124-7B meets the predeclared strict-grader damage rule. Its targeted free-rescore penalty is \FourShotOlmoFreePenalty{}, whose interval includes zero. The rescore revisits only answers without a readable box; it does not revisit incorrect boxed answers. The plain and own-chat box rates are \FourShotOlmoPlainBoxRate{} and \FourShotOlmoChatBoxRate{}. The result is therefore consistent with an answer-format effect, but it does not rule out content differences. A few in-context examples largely protect the tested families; the large zero-shot damage remains shown only for Qwen.

\section{The Held-Out Prompt Test}
\label{app:heldout}

\begin{figure*}[t]
\centering
  \includegraphics[width=0.8\textwidth]{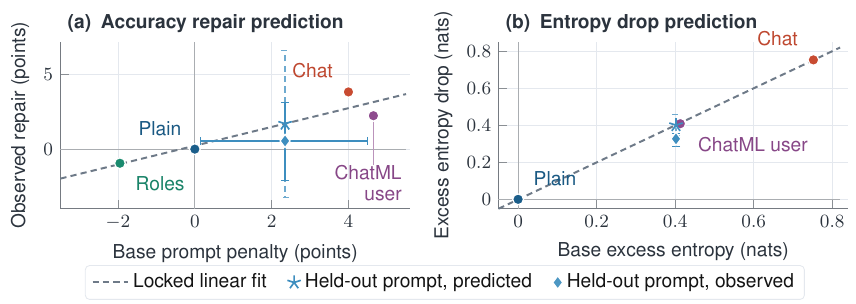}
  \caption{Original locked fits from Base prompt damage to repair (positive x-axis values indicate greater base-model prompt damage). Accuracy uses the standard protocol; entropy uses temperature \EntropyTemp{}, top-$p$ \RecipeRolloutTopP{}, \EntropyTokens{} tokens, and \EntropyAnswers{} answers. Roles is absent from panel~b because its own-prompt entropy did not exist when the prediction was locked. Stars show held-out ChatML system; its entropy whisker is an arm-side sensitivity interval. This appendix reports a post hoc through-origin sensitivity analysis.}
  \label{fig:heldout}
\end{figure*}

The locked fit used ordinary least squares with a free intercept and included the structural Plain point. It predicted \HeldPrediction{} points of repair (nominal prediction interval \HeldPredictionPI{}). Observed repair was \HeldObserved{}, so the observed-minus-predicted miss was \HeldMiss{}. Figure~\ref{fig:heldout} shows the locked fits.

The preregistered held-out test is underpowered. Because Plain is the origin by definition, a post hoc through-origin fit uses the \HeldOriginArms{} trained non-plain arms. Its slope is \HeldOriginSlope{} and it predicts \HeldOriginPrediction{} repair for the held-out ChatML system arm. Observed repair is \HeldObserved{}, a joint-bootstrap miss of \HeldOriginMiss{}.

The held-out penalty is only \HeldPenalty{}, below the \RuleOneMissThreshold-point rule bar, so any repair from none to full passes the accuracy rule. This is weak evidence even though the rejection condition does not fire. ChatML user repairs \ChatmlUserRepair{} of \ChatmlUserPenalty{}; the data do not identify why the prompts differ.

The locked entropy prediction was \HeldEntropyPred{} nats. The held-out point estimate was \HeldEntropyObs{} nats. The nominal prediction interval uses \HeldLockedEntropyDf{} residual degree of freedom and treats the input-arm estimates as fixed. The observation bracket varies only the held-out arm.

Adding ChatML stop IDs moves every MATH-500 accuracy by at most \StopMaxMathChange{} points. The stopped repair is \HeldStopRepair{} and its miss is \HeldStopMiss{}, crossing no threshold. The registered test remains standard-protocol.

The locked fit used ordinary least squares with a free intercept and counted the structural Plain origin as a data point, treating arm estimates as fixed. In the post hoc sensitivity reanalysis, we exclude Plain, fit $\text{repair}=\beta\,\text{penalty}$ through the origin on the \HeldOriginArms{} trained non-plain arms, and jointly resample all \HeldBootstrapCells{} Base/trained/prompt cells by problem before refitting $\beta$ (covering problem-sampling noise, not training-seed noise). Because per-problem Base entropy values were not saved at evaluation time, only point fits are possible for entropy, making the original nominal entropy interval anticonservative.

\section{An Idealized Two-Mode Model}
\label{app:theory}

Following the template-mismatch observation of \citet{liu2025understanding}, we use an idealized mixture to illustrate when reducing off-task responses could affect accuracy and entropy.

\paragraph{The accounting identity needs no model.}
Let $P$ be the base prompt penalty, $R$ be repair, and $\operatorname{Res}$ be the trained model's chat accuracy minus its plain accuracy. Expanding Equation~(\ref{eq:accounting}) gives the exact identity $R=P+\operatorname{Res}$. It needs no assumptions. The relation holds before rounding for the point estimates in Table~\ref{tab:accounting}. Bootstrap intervals are computed separately, so their endpoints need not add.

\paragraph{A relaxed two-mode model.}
Let $f\in\{p,c\}$ denote the plain or chat format, $j\in\{0,1\}$ the base or trained model, and $x$ a problem. A response is on task or derailed, with derailment probability $d_f^j(x)$. Its conditional accuracy is $a_f^j(x)$ on task and $b_f^j(x)$ when derailed. We idealize these accuracies as format invariant: $a_c^j=a_p^j=:a^j$ and $b_c^j=b_p^j=:b^j$, pointwise in $x$. We allow $b^j(x)>0$: Appendix~\ref{app:derail} reports 46 correct detector-derailed chat answers for Qwen2.5-Math and 43 for Qwen3, and some recover after the flagged span.

\begin{align}
A_f^j&=\mathbb{E}_x\!\left[(1-d_f^j)a^j+d_f^j b^j\right],\\
B_j&=\mathbb{E}_x\!\left[(d_c^j-d_p^j)(a^j-b^j)\right].
\end{align}
Direct subtraction gives
\begin{align}
P&=\mathbb{E}_x\!\left[(d_c^0-d_p^0)(a^0-b^0)\right]=B_0,\\
\operatorname{Res}&=-\mathbb{E}_x\!\left[(d_c^1-d_p^1)(a^1-b^1)\right]=-B_1,\\
R&=B_0-B_1.
\end{align}
The proof expands $A_p^0-A_c^0$ and $A_c^1-A_p^1$, then uses the accounting identity. If training removes the extra chat derailment, so $d_c^1(x)=d_p^1(x)$ for every $x$, then $B_1=0$ and $R=P$. Since $P=B_0$ and $R=B_0-B_1$, $0\le R\le P$ if and only if $0\le B_1\le B_0$. Small aggregate residuals do not validate conditional format invariance: format effects or problem-level terms can cancel in the expectation.

\paragraph{Entropy in the two-mode limit.}
Let $Y$ be a full response, $Z\in\{O,D\}$ its mode, and $d=\Pr(Z=D)$. Suppose the modes have disjoint supports, so $Z$ is determined by $Y$. If $H_O$ and $H_D$ are the sequence entropies within the two modes, then
\begin{equation}
H(Y)=h(d)+(1-d)H_O+dH_D,
\label{eq:mode-entropy}
\end{equation}
where $h$ is binary entropy. To prove the identity, use $H(Z\mid Y)=0$ and the chain rule:
 $H(Y)=H(Y,Z)=H(Z)+H(Y\mid Z)$.
If training moves $d$ to zero while leaving the on-task distribution fixed, the signed before-minus-after change is
\begin{equation}
\Delta H=h(d)+d(H_D-H_O).
\end{equation}
Entropy strictly decreases when $h(d)+d(H_D-H_O)>0$. Equality leaves entropy unchanged.

For the exact pooled per-token version, let $\ell_O$ and $\ell_D$ be the expected response lengths and let $\bar\ell=(1-d)\ell_O+d\ell_D$. Sequence entropy per expected generated token is
\begin{align}
\bar H_{\mathrm{tok}}
&=\frac{h(d)+(1-d)H_O+dH_D}{\bar\ell}\\
&=\frac{h(d)}{\bar\ell}
+\frac{(1-d)\ell_O}{\bar\ell}\frac{H_O}{\ell_O}
+\frac{d\ell_D}{\bar\ell}\frac{H_D}{\ell_D}.
\label{eq:pooled-token-entropy}
\end{align}
After derailment is removed, the value is $H_O/\ell_O$. The signed per-token change is Equation~(\ref{eq:pooled-token-entropy}) minus $H_O/\ell_O$. The pooling weights depend on expected mode lengths. This sequence-entropy rate is distinct from an average of per-answer entropy means.

This entropy calculation is only an illustrative limiting case. Our data show on-task sharpening too: the plain runs also lose entropy, and censored chat prefixes also sharpen (Section~\ref{sec:entropy} and Appendix~\ref{app:entropy}). Removing a derailed mode therefore does not explain the measured curves by itself.

\paragraph{What this does not show.}
The model does not show that RLVR gains are generally spurious, that detector flags are a true latent mode, or that training caused a particular part of the gain. It does not establish format-invariant conditional accuracies, and a small residual cannot do so. It also makes no claim about gradients, optimization speed, shared-parameter dynamics, or model families outside the tested setting.

\begin{table*}[p]
\centering
\small
\renewcommand{\arraystretch}{1.0}
\begin{tabular}{@{}>{\raggedright\arraybackslash}p{0.20\textwidth}>{\raggedright\arraybackslash}p{0.27\textwidth}>{\raggedright\arraybackslash}p{0.18\textwidth}>{\raggedright\arraybackslash}p{0.27\textwidth}@{}}
\toprule
Experiment & Model and method & Seeds and steps & Evaluation and paper use \\
\midrule
Base scale and format trigger & \ScaleModels{} Qwen bases; evaluation only & sampling seed~0 & Entropy protocol; Figures~\ref{fig:scale} and~\ref{fig:trigger} and Tables~\ref{tab:trigger} and~\ref{tab:scale} \\
Instruction-placement ablation & both main Qwen bases; evaluation only & sampling seed~0 & Standard and entropy; Table~\ref{tab:trigger} \\
Matched \chat/\plain{} training & Qwen3-1.7B-Base; GRPO & training seeds~0,~1; \TrainSteps{} steps & Standard and entropy; Section~\ref{sec:matched} \\
\roles{} control & Qwen3-1.7B-Base; GRPO & training seed~0; step~\RolesStopStep{} partial & Standard and entropy; Section~\ref{sec:specific} \\
Partial scale replication & Qwen3-4B-Base; GRPO & training seeds~0,~1; \FourBCommonSteps{} common steps & Entropy curves; Figure~\ref{fig:collapse} \\
Partial 4B accounting & Qwen3-4B-Base; GRPO & training seeds~0,~1; step~\QFourStep{} & Standard; Figure~\ref{fig:accounting} and Table~\ref{tab:accounting} \\
Matched-prompt replication & Qwen2.5-Math-1.5B; GRPO & training seed~0; \TrainSteps{} steps & Standard and entropy; Section~\ref{sec:specific} \\
Qwen2.5 accounting & Qwen2.5-Math-1.5B; \QTwoAccountingRows{} RL-from-Base variants & seed~0; GRPO also seed~1; \TrainSteps{} steps & MATH-500 and GSM8K; Figure~\ref{fig:accounting} and Tables~\ref{tab:accounting} and~\ref{tab:gsm-accounting} \\
Qwen3 algorithm accounting & Qwen3-1.7B-Base; GRPO, Dr.~GRPO, RLOO & training seed~0; \TrainSteps{} steps & MATH-500 and GSM8K; Figure~\ref{fig:accounting} and Tables~\ref{tab:accounting} and~\ref{tab:gsm-accounting} \\
Completion evaluation & Qwen3 Base, RL, and SFT checkpoints; evaluation only & one sampling seed per checkpoint & MATH-500 pass@\PassBudget{} and OlympiadBench pass@\OlympiadBudget{}; Table~\ref{tab:qwen3-completion} \\
SFT and SFT-to-GRPO & Qwen2.5-Math; MATH or NuminaMath SFT, then GRPO under \chat{} & seeds listed in Table~\ref{tab:gsm-accounting} & MATH-500 and GSM8K accounting; Table~\ref{tab:gsm-accounting} \\
Oat-Zero-1.5B test & Qwen2.5-Math-1.5B; Dr.~GRPO public checkpoint; evaluation only & sampling seed~0 & Prompt accounting; Figure~\ref{fig:accounting} and Table~\ref{tab:accounting} \\
$\pi_1$ test & Qwen2.5-Math-1.5B; GRPO public checkpoint; evaluation only & sampling seed~0 & Prompt and decoding protocols; Table~\ref{tab:pi1} \\
Held-out prompt test & Qwen3-1.7B-Base; ChatML user and ChatML system GRPO & training seed~0 (held-out arms); \TrainSteps{} steps & Standard and entropy; Section~\ref{sec:prereg} and Figure~\ref{fig:heldout} \\
Early-lag tests & both main Qwen bases; GRPO & Qwen3 seed~0; Qwen2.5 seeds~0,~1 & Early shared-\plain{} accuracy; Section~\ref{sec:prereg} \\
Stop-token sensitivity & Qwen3-1.7B-Base; evaluation only & sampling seed~0 & MATH-500 accuracy; Appendix~\ref{app:heldout} \\
End-of-turn stop sensitivity & Qwen2.5-Math Base and Oat-Zero-1.5B; evaluation only & sampling seed~0 & MATH-500 accuracy; Appendix~\ref{app:stopping} \\
Reinforce-Ada test & Qwen2.5-Math-1.5B; GRPO-style adaptive-sampling public checkpoint; evaluation only & sampling seed~0 & Prompt accounting; Figure~\ref{fig:accounting} and Table~\ref{tab:accounting} \\
Longer-cap stopping control & both main Qwen bases; evaluation only & sampling seed~0 & \LongCapTokens-token standard evaluation; Table~\ref{tab:stopping} \\
Oat-Zero-7B test & Qwen2.5-Math-7B; Dr.~GRPO public checkpoint; evaluation only & sampling seed~0 & Prompt accounting; Figure~\ref{fig:accounting} and Table~\ref{tab:accounting} \\
SimpleRL-Zoo-7B test & Qwen2.5-Math-7B; independent public checkpoint; evaluation only & sampling seed~0 & Inferred-prompt accounting; Figure~\ref{fig:accounting} and Table~\ref{tab:accounting} \\
Competition scope & Qwen2.5-Math Base and Oat-Zero-1.5B; evaluation only & sampling seed~0 & AIME 2024/2025 and AMC 2023 avg@\OlympiadBudget{}; Table~\ref{tab:competition} \\
Zero-shot cross-family screen & seven non-Qwen bases (six completed) plus \FourShotQwenReferenceCount{} Qwen references; evaluation only & sampling seed~0 & MATH-500 standard evaluation; Table~\ref{tab:cross-family} \\
Four-shot cross-family screen & \FourShotNonQwenCount{} non-Qwen bases plus \FourShotQwenReferenceCount{} Qwen references; evaluation only & sampling seed~0 & Matched examples in plain text or family chat turns; Table~\ref{tab:cross-family-fourshot} \\
Qwen3 decoding sensitivity & Base and matched chat/plain GRPO checkpoints & sampling seed~0 & Training decoding and Base temperature/top-$p$ grid; Section~\ref{sec:specific} \\
Human detector validation & three small Qwen bases; evaluation only & blinded sampling seed~0 & Window labels; Table~\ref{tab:human-validation} \\
\bottomrule
\end{tabular}
\caption{Experiment overview. Partial experiments remain labelled as such. ``Standard'' and ``entropy'' refer to the evaluation protocols in Section~\ref{sec:setup}.}
\label{tab:experiments}
\end{table*}

\section{Extended Limitations}
\label{app:limits}

Training evidence is Qwen-only. The matched four-shot screen suggests that examples largely protect the tested families. Its one strict-grader loss becomes unresolved under a targeted rescore of answers without readable boxes, which is consistent with an answer-format effect but does not rule out content differences (Table~\ref{tab:cross-family-fourshot}). The screen does not test zero-shot training outside Qwen. Gemma~3 could not enter because vLLM rejected fp16 on the Tesla T4, a data-center GPU with limited memory and no bfloat16 support in this setup.

The benchmark claim is also narrow. MATH-500 may overlap pretraining. AIME 2025 postdates Qwen2.5-Math, but its \AimeTwentyFiveProblems{} problems put Base near floor and show almost no prompt penalty. AIME 2024 and AMC 2023 are only less likely to overlap training, not proven clean. The result therefore applies to MATH-500-like benchmarks with enough Base accuracy to reveal damage.

The mechanism evidence has measurement limits. Study-team raters and a rule-like detector are not independent, and the detector fails on general Qwen2.5-1.5B. We leave position-matched and masked-window entropy controls to future work because per-token rollout trajectories were not retained during evaluation, and the detector-by-truncation table is unavailable for the same reason. Cap hits explain much of the Qwen2.5-Math association, but completed-only scoring selects cases; a longer cap and an end-of-turn stop do not remove the main result (Table~\ref{tab:stopping}).

The training evidence has few seeds and partial 4B runs. Problem bootstraps omit training variation. Early-step checkpoints were not saved for Qwen3 seed~1, so the early-lag test remains single-seed. The held-out test is underpowered and its original entropy interval was anticonservative.

Finally, repair is defined by prompt invariance, not by reward quality. A spurious-reward control and more independent RL recipes would require new training and are out of scope. Only two of the four pre-registered public checkpoints meet the half-gain criterion, both from the Oat-Zero family. SimpleRL-Zoo-7B also meets the numerical mark, under its inferred training prompt. These mixed outcomes do not support a claim about public RLVR in general.

\section{Experiment Overview}
\label{app:experiments}

Table~\ref{tab:experiments} summarizes all experimental suites reported in this paper, grouped across four complementary strands. First, evaluation-only mechanism studies characterize base-model chat derailment across \ScaleModels{} Qwen checkpoints, isolate token-boundary and instruction-placement triggers, validate the entropy detector through blinded human annotation, and test stopping-token and output-cap controls.

Second, matched-prompt RLVR training runs compare \chat{}, \plain{}, \roles{}, and intermediate ChatML prompts on Qwen3-1.7B-Base, Qwen2.5-Math-1.5B, and partial Qwen3-4B-Base scale checks across GRPO, Dr.~GRPO, RLOO, KL/entropy regularizers, and SFT-initialized baselines on MATH and NuminaMath. Third, public-checkpoint tests evaluate five released RLVR models (Oat-Zero-1.5B, Oat-Zero-7B, $\pi_1$, Reinforce-Ada, and SimpleRL-Zoo-7B) under both reconstructed training prompts and the shared \plain{} baseline, supplemented by decoding-protocol and stopping sensitivity checks. Finally, scope evaluations probe competition benchmarks (AIME 2024, AIME 2025, AMC 2023) and zero-shot and matched four-shot cross-family screens across non-Qwen open base models.

\end{document}